\ifdefined\directlua
\IfFormatAtLeastTF{2025-11-01}{%
	\DocumentMetadata{
		lang=en, pdfversion=2.0, pdfstandard=ua-2,
		testphase=latest, tagging=on, tagging-setup={math/setup=mathml-SE}
	}%
	\NewEnvironmentCopy{manuscriptTaggedProof}{proof}%
}{}
\fi

\documentclass[sigconf,nonacm]{acmart}[2026/11/01]
\setcopyright{none}
\acmDOI{}
\acmISBN{}
\hypersetup{pdfauthor={Qianglin Wen, Xiangkun Wu, Ting Li, Niansheng Tang, Chengchun Shi, Yingying Zhang, Hongtu Zhu}}
\makeatletter
\IfDocumentMetadataT{%
	\RenewEnvironmentCopy{proof}{manuscriptTaggedProof}
	\AddToHook{begindocument/end}{\let\@footnotetext@nolink\@footnotetext}
	\AddToHook{cmd/@mkauthors/before}{\tagpdfparaOff}
	\AddToHook{cmd/@typeset@author@bx/before}{\tagpdfparaOn}
	\AddToHook{cmd/@typeset@author@bx/after}{\tagpdfparaOff}
	\AddToHook{cmd/@mkauthors/after}{\tagpdfparaOn}
}
\IfDocumentMetadataF{%
	\@ifundefined{KV@Gin@alt}{\define@key{Gin}{alt}{}}{}%
	\@ifundefined{KV@Gin@artifact}{\define@key{Gin}{artifact}[true]{}}{}%
}
\makeatother
\AddToHook{cmd/maketitle/after}{\hypersetup{pdfsubject={Reinforcement learning and operations research}}}
\usepackage{amsmath}
\usepackage{booktabs}
\usepackage{tabularx}
\usepackage{multirow}
\usepackage{algorithm}
\usepackage{algorithmic}
\IfDocumentMetadataT{\tagpdfsetup{float/new=algorithm}}

\newcommand{\E}{\mathbb{E}}

\newcommand{\calD}{\mathcal{D}}
\newcommand{\calM}{\mathcal{M}}
\newcommand{\calB}{\mathcal{B}}

\newcommand{\wh}{\widehat}
\newcommand{\wt}{\widetilde}

\newcommand{\mathvec}[1]{\ifPDFTeX\boldsymbol{#1}\else\symbf{#1}\fi}

\newtheorem{cor}{Corollary}
\newtheorem{asmp}{Assumption}
\newtheorem{prop}{Proposition}

\newtheorem{calibLemma}{Lemma}
\graphicspath{{figures/}}
\begin{document}
	
	\title{Dynamic Subsidy Allocation with Budget-Feasible Stochastic Policies and Reliable Reinforcement Learning}

	
	\author{Qianglin Wen}
	\orcid{0009-0006-1377-4402}
	\affiliation{\department{Yunnan Key Laboratory of Statistical Modeling and Data Analysis}
		\institution{Yunnan University}
		\city{Kunming}\state{Yunnan}\country{China}}
	\email{qianglin@mail.ynu.edu.cn}
	
	\author{Xiangkun Wu}
	\orcid{0009-0009-3999-2135}
	\affiliation{\department{School of Mathematical Sciences}
		\institution{Zhejiang University}
		\city{Hangzhou}\country{China}}
	\email{12235031@zju.edu.cn}
	
	\author{Ting Li}
	\orcid{0009-0005-0745-9599}
	\authornote{Ting Li, Yingying Zhang, and Hongtu Zhu are co-corresponding authors.}
	\affiliation{\department{School of Statistics and Data Science}
		\institution{Shanghai University of Finance and Economics}
		\city{Shanghai}\country{China}}
	\email{tingli@mail.shufe.edu.cn}
	
	\author{Niansheng Tang}
	\orcid{0000-0001-7033-3845}
	\affiliation{\department{Yunnan Key Laboratory of Statistical Modeling and Data Analysis}
		\institution{Yunnan University}
		\city{Kunming}\state{Yunnan}\country{China}}
	\email{nstang@ynu.edu.cn}
	
	\author{Chengchun Shi}
	\orcid{0000-0001-7773-2099}
	\affiliation{\department{Department of Statistics}
		\institution{London School of Economics and Political Science}
		\city{London}\country{United Kingdom}}
	\email{c.shi7@lse.ac.uk}
	
	\author{Yingying Zhang}
	\orcid{0000-0001-8317-6148}
	\authornotemark[2]
	\affiliation{\department{School of Statistics}
		\institution{East China Normal University}
		\city{Shanghai}\country{China}}
	\email{yyzhang@fem.ecnu.edu.cn}
	
	\author{Hongtu Zhu}
	\correspondingauthor
	\orcid{0000-0002-6781-2690}
	\authornotemark[2]
	\affiliation{\institution{University of North Carolina at Chapel Hill}
		\city{Chapel Hill}\state{NC}\country{United States}}
	\email{htzhu@email.unc.edu}

	\renewcommand{\shortauthors}{{Wen et al.}}
	\begin{abstract}
		Online marketplaces increasingly rely on subsidy allocation as a key
		mechanism to regulate marketplace dynamics, stimulate participation,
		and improve service efficiency. In ride-hailing platforms, allocating a
		shared subsidy budget across heterogeneous cities and time periods
		requires sequential decisions, where current incentives affect both
		immediate marketplace outcomes and future resource availability.
		Such decisions are challenging because large-scale online
		experimentation is costly and existing reinforcement learning methods
		may require additional constraint handling or exploit inaccurate
		simulator predictions. We propose SAC-SA, a reliable reinforcement
		learning framework for dynamic subsidy allocation under shared budget
		constraints. SAC-SA introduces a reserve-gated Beta--Dirichlet actor
		that decomposes each subsidy decision into how much budget to spend and
		where to allocate it, generating feasible actions by construction
		without post-hoc projection. To improve policy reliability under
		limited feedback, SAC-SA learns an uncertainty-aware simulator from
		historical interaction logs, performs pessimistic policy optimization,
		and iteratively refines the simulator and policy with limited
		target-environment interactions. {Across the fully synthetic benchmark,
			the real-data-calibrated semi-synthetic benchmark, and the public-grid-calibrated
			city-panel benchmark,} SAC-SA achieves the highest mean {episode net return}
		in most settings when evaluated against operational heuristics, decision-focused
		optimization, and constrained RL baselines.
	\end{abstract}

	
	
	\maketitle

\begingroup\small\raggedright
\noindent\textbf{Publication Note.}
A shorter version of this work was accepted to the Research Track of the
33rd ACM SIGKDD Conference on Knowledge Discovery and Data Mining
(KDD~2027), to be held August~1--5, 2027, in San Jose, CA, USA.
The conference paper will appear in Volume~1 of the proceedings
(\url{https://doi.org/10.1145/3862868.3871169}).
This author-prepared extended version includes full proofs, implementation
details, simulator diagnostics, and supplementary experiments.
\par\endgroup
	
	\begingroup\small\raggedright
	\noindent\textbf{Resource Availability:}
	
	The source code and experiment configurations for SAC-SA
	and the RL baselines are publicly available on
	\href{https://github.com/QianglinSIMON/sac-sa-reproduction-artifact}
	{GitHub}. A versioned archive of the code is available on
	\href{https://doi.org/10.5281/zenodo.24710156}
	{Zenodo}.
	
	\par
	\endgroup
	
	\section{Introduction}
	\label{sec:introduction}
	
	\begin{figure*}[t]
		\def\figurealt{Four panels connect a ride-hailing platform, a learned
			simulator, a Beta-Dirichlet actor and pessimistic SAC. A log of city
			states, subsidies and outcomes feeds the simulator. Two actor branches
			choose the amount to spend and its shares across cities. Their outputs
			combine into a subsidy action that goes back to the simulator. The
			simulator supplies a response, a next state and a simulator uncertainty score
			for training. The lower arrows trace the policy into the controlled
			target environment and the resulting trajectories back to policy
			updates and the cumulative log.}
		\centering
		\includegraphics[alt={\figurealt},width=0.86\textwidth]{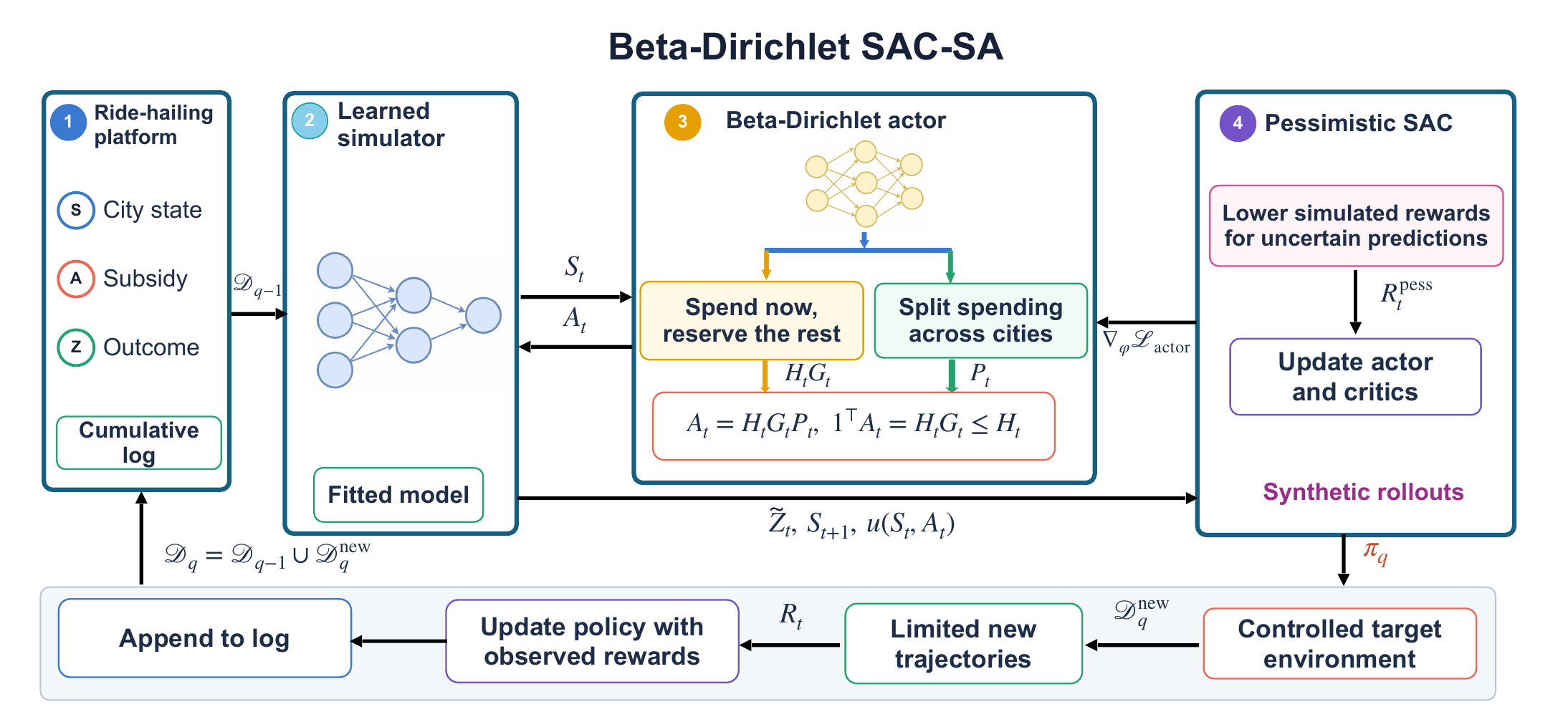}
		\caption{SAC-SA workflow: SAC-SA trains a budget-feasible policy in a learned simulator with {a reward penalty for simulator uncertainty}, then uses limited target feedback to refine both the policy and the simulator.}
		\label{fig:sacsa-workflow}
		\Description{\figurealt}
	\end{figure*}
	
	Ride-hailing platforms rely on subsidies as an important mechanism to balance supply and demand and improve marketplace efficiency. By providing incentives to drivers, platforms can encourage supply availability and improve service coverage, while rider-side subsidies can stimulate demand and enhance user engagement. These incentive mechanisms are widely used to mitigate temporary supply–demand imbalance, reduce passenger waiting time, and improve matching quality. As ride-hailing markets become increasingly dynamic and geographically diverse, designing effective incentive strategies has become a critical operational challenge for modern platforms.
	
	In practice, subsidy allocation requires repeated decisions across cities and time periods under a shared budget constraint. At each decision point, a platform must determine not only how much subsidy to provide but also how to distribute limited resources among cities with different demand patterns, supply conditions, and responses to incentives. Such decisions are inherently sequential: current interventions affect not only immediate marketplace outcomes but also future demand–supply conditions. {Rule-based pacing and demand--supply balancing provide simple operational references in our experiments. Spatial incentives have been studied as a way to regulate supply and demand \citep{zhu2021meanfield,wu2022spatiotemporal}. Decision-focused learning has also been used to optimize city-level subsidies \citep{yang2025decisionfocused}. Our one-step comparator ranks feasible allocations by an uncertainty-adjusted immediate-reward score. }Reinforcement learning provides a natural framework for modeling such long-horizon decisions and has recently been explored for ride-hailing subsidy optimization \citep{zhu2021meanfield,wu2022spatiotemporal,huang2024dynamic}.
	
	A key challenge is that subsidy allocation is subject to a shared budget constraint across cities and time periods. The set of feasible actions changes with the remaining budget. Lagrangian methods have been used to control expected marketing costs offline \citep{cai2023marketing} and to adjust coupon decisions as competitors change prices \citep{shi2025order}. In our setting, each sampled allocation must respect the available budget. The policy must decide how much to spend now and how to divide that amount across cities.
	
	Another challenge arises from the limited availability of online experimentation. Offline reinforcement learning has been used to learn passenger incentives from historical trips \citep{wu2022spatiotemporal}. Historical interactions only cover a limited range of subsidy decisions, and learned response models or simulators may provide unreliable evaluations when policies select rarely observed subsidy strategies. Such extrapolation errors can lead to overly optimistic policy improvements. Offline model-based methods address model error through reward penalties \citep{yu2020mopo} or pessimistic dynamics \citep{kidambi2020morel}. In subsidy allocation, the policy must also account for a shared budget and the long-term effects of its actions across heterogeneous cities.
	
	In this work, we formulate dynamic subsidy allocation in ride-hailing
	platforms as a budget-constrained sequential decision problem and develop Soft Actor-Critic for Subsidy Allocation (SAC-SA), a reliable policy learning framework for adaptive incentive
	control. Our framework integrates a constraint-preserving stochastic
	actor, uncertainty-aware simulator-based policy optimization, and
	iterative refinement with limited online feedback. Specifically, we
	introduce a reserve-gated Beta--Dirichlet actor that
	{draws a spending fraction \(G_t\) and a vector of city shares
		\(P_t\). With \(H_t\) remaining at period \(t\), the actor allocates
		\(A_t=H_tG_tP_t\) across cities and reserves \(H_t(1-G_t)\) for later
		periods. Each sampled allocation is therefore feasible} without post-hoc
	projection. Figure~\ref{fig:sacsa-workflow} {shows one outer
		round \(q\). SAC-SA fits the simulator to the cumulative log
		\(\calD_{q-1}\) and trains a policy \(\pi_q\) in that simulator.
		{Starting from \(\pi_q\), SAC-SA collects trajectories in the controlled target environment for
			actor--critic updates and adds them to the log to form \(\calD_q\). The critic updates use observed rewards,
			and SAC-SA refits the simulator to the expanded log in the next round.}} Our main contributions are summarized as follows:
	\begin{itemize}
		
		\item We formulate multi-city dynamic subsidy allocation in ride-hailing
		platforms as a budget-constrained sequential decision-making problem.
		Unlike static allocation approaches, our formulation captures the
		coupling between current subsidy decisions, future marketplace
		dynamics, and remaining budget across cities and time periods.
		
		\item We develop SAC-SA, an uncertainty-aware simulator-based policy
		learning framework for reliable subsidy optimization under limited
		online feedback. The proposed reserve-gated Beta--Dirichlet actor
		factorizes subsidy decisions into two components: how much budget to
		spend at the current stage and how to distribute the spending across
		cities. This parameterization generates budget-feasible actions by
		construction without post-hoc projection. We further incorporate
		uncertainty-penalized simulator rollouts and iterative policy refinement
		to improve policy reliability as additional interaction data become
		available.
		
		\item We provide theoretical analysis and comprehensive empirical
		evaluation of the proposed framework. {Across five settings on the fully synthetic
			benchmark (Synthetic), the real-data-calibrated semi-synthetic benchmark (A/A), and the
			public-grid-calibrated city-panel benchmark (Grid), SAC-SA achieves a higher final-round
			mean episode net return than the operational heuristics and the decision-focused comparator.}
		We also compare SAC-SA with constrained RL methods and alternative policy parameterizations.
		Furthermore, we characterize the actor's feasible support and the concentration restriction imposed by a joint Dirichlet.
		{For one-step allocation decisions, we derive a conditional bound on expected net-reward suboptimality.}
		{In addition, we examine how {episode net return varies} with the number of cities and how new observations help the policy adapt to a change in transition dynamics.}
		
	\end{itemize}
	\section{Related Work}
	\label{sec:related-work}
	\textbf{Dynamic Subsidy Allocation in Ride-Hailing Platforms.} {Equilibrium models relate prices and subsidies to market participation
		\citep{fang2017prices}.}
	{Other work estimates how subsidies affect drivers' online time
		\citep{xie2023causal} or uses decision-focused learning to allocate subsidies
		\citep{yang2025decisionfocused}.} At Uber, estimated responses guide
	the allocation of weekly incentive budgets across cities \citep{chen2024marketplace}.
	A multi-service ride-hailing system estimates how passengers respond to
	discounts and updates its budget allocation over a rolling horizon
	\citep{yu2024multiclass}. While these approaches provide effective solutions for
	subsidy optimization, they typically focus on immediate responses
	and do not explicitly model the long-term evolution of marketplace
	states induced by sequential subsidy decisions.
	
	{Sequential models capture how incentives affect a market over time.}
	{Mean-field MDPs link subsidies to market dynamics across regions and time
		\citep{zhu2021meanfield}, while offline RL learns passenger incentives from historical trips
		\citep{wu2022spatiotemporal}.}
	{For driver incentives, \citet{huang2024dynamic} combine change-point detection
		with TD3 \citep{fujimoto2018td3} to adjust regional subsidies as demand changes.}
	{In our setting, cities share a budget that carries over between periods.}
	{Each continuous action must fit the remaining budget, and the policy must account
		for simulator uncertainty.}
	Other studies adjust coupons in response to competitors' prices in a
	simulated market \citep{shi2025order}. {D{\normalcolor $^3$}-Subsidy converts city-level signals into subsidies for
		individual order--driver pairs and evaluates them in online A/B testing
		\citep{chen2026d3subsidy}.}
	
	\noindent\textbf{Budget-Constrained Sequential Allocation.} {Constrained Markov decision processes and bandits with knapsacks model sequential
		decisions under resource limits \citep{altman1999cmdp,badanidiyuru2018bandits}.}
	{In incentive marketing, constrained MDPs and offline RL use historical data to
		allocate budgets \citep{xiao2019model,cai2023marketing}.}
	{Sequence-aware constrained optimization allocates coupons across repeated user
		visits \citep{kong2026saco}.}
	{In our setting, each sampled vector of city subsidies must fit the remaining
		budget.}
	
	\noindent\textbf{Reliable Policy Learning with Learned Simulators.} Learned simulators generate synthetic experience to reduce costly online interactions.
	Model-based RL improves sample efficiency through iterative model learning and simulated planning \citep{sutton1990integrated,chua2018deep}.
	Outside the observed data distribution, policy optimization may exploit simulator errors and yield unreliable decisions. {MBPO limits model exposure through short simulated rollouts \citep{janner2019mbpo}. MOPO penalizes predicted reward using {simulator uncertainty} \citep{yu2020mopo}, MOReL constructs a pessimistic model in poorly supported regions \citep{kidambi2020morel}, and CQL regularizes value estimates for offline learning \citep{kumar2020conservative}.} More recent offline-to-online approaches
	further study how limited online interactions can refine policies
	initialized from logged data \citep{lee2022offline,nakamoto2023calql}.
	Our work combines these ideas for dynamic subsidy allocation by
	iteratively updating a learned simulator and policy with limited
	controlled target-environment interactions, while accounting for budget constraints and
	heterogeneous marketplace responses.

	Dirichlet policies have been used to divide power among batteries
	\citep{tian2022dirichlet} and to allocate a portfolio among assets and cash
	\citep{yang2022dirichlet}. Differentiable layers can also approximate projection
	onto an input-dependent convex set \citep{grontas2026pinet}.
	Our actor models the fraction of budget spent with a Beta distribution and
	the relative city shares with a separately parameterized Dirichlet distribution.
	{TD3-$\Pi$net uses a differentiable projection to keep subsidies nonnegative
		and their sum within the remaining budget. After offline training, CQL-FT and
		MOPO-FT fine-tune on new target episodes under the same per-round limit as SAC-SA.}
	SAC updates, pessimistic simulated rewards and Dyna-style refinement have established precedents.
	The allocation-specific question is whether a stochastic policy benefits from learning
	the variability of total spending separately from the variability of its city shares.
	
	\section{Problem Formulation}
	\label{sec:problem-formulation}
	
	{A ride-hailing platform allocates one budget across {\normalcolor $M$}
		heterogeneous cities over {\normalcolor $T$} decision intervals.} {At each interval, it observes the joint market state and chooses city subsidies,
		accounting for future market conditions and the budget left to spend.}
	
	\subsection{Sequential Subsidy Allocation}
	
	Let
	$
	S_t=(S_{1t},\ldots,S_{Mt},H_t,\tau_t)
	$ 
	denote the platform-level state at decision step $t$, where $S_{mt}$
	represents the local demand--supply condition and marketplace context
	of city $m$, $H_t$ is the remaining subsidy budget, and $\tau_t$
	denotes the time information. Given the observed joint state $S_t$,
	the platform selects a subsidy allocation vector
	\[
	A_t=(A_{1t},\ldots,A_{Mt})^\top\in\mathbb{R}_+^M,
	\]
	where $A_{mt}$ is the subsidy assigned to city $m$ at time $t$.
	{In the conditionally independent special case, each city's stochastic response and local next state have a local kernel,}
	\[
	(Z_{mt},S_{m,t+1})
	\sim
	\mathcal P_{m,t}(\cdot|S_{mt},A_{mt}),
	\quad m=1,\ldots,M,
	\]
	where $Z_{mt}$ denotes the marketplace response of city $m$.
	{Writing $S^{\rm loc}_{t+1}=(S_{1,t+1},\ldots,S_{M,t+1})$, their joint kernel in this case is}
	\[
	{\mathcal P_t(Z_t,S^{\rm loc}_{t+1}\mid S_t,A_t)}
	=
	\prod_{m=1}^{M}
	\mathcal P_{m,t}(Z_{mt},S_{m,t+1}|S_{mt},A_{mt}).
	\]
	The next period starts with $H_{t+1}=H_t-\mathbf{1}^{\top}A_t$ left to spend.
	A common shock can affect several cities even when each city's expected response
	depends only on its own subsidy for a given state.
	Modeling city outcomes and next states jointly given $S_t$ and $A_t$ also allows
	a subsidy in one city to change demand in another.
	{These kernels describe a single interval. When shocks are correlated across intervals, the benchmark
		environment retains a daily shock path and the policy observes only \(S_t\).}
	In all three cases, spending at most $H_t$ each period keeps total spending
	within the initial budget on every trajectory.

	{The per-period net reward is} $R_t
	=
	\mathbf{1}^{\top}Z_t-\mathbf{1}^{\top}A_t$, where $\mathbf{1}^{\top}Z_t=\sum_{m=1}^{M}Z_{mt}$ represents the total
	marketplace response and $\mathbf{1}^{\top}A_t=\sum_{m=1}^{M}A_{mt}$
	denotes the total subsidy spending at time $t$. The objective is to
	learn a joint allocation policy $\pi(A_t|S_t)$ that maximizes the
	{expected episode net return},
	\[
	J(\pi)
	=
	\mathbb{E}_{\pi}
	\left[
	\sum_{t=1}^{T}R_t
	\right].
	\]
	{We evaluate policies using $J(\pi)$. SAC-SA uses the {simulator uncertainty} penalty only in simulated training rewards (Section~\ref{sec:pessimistic}).}
	
	\subsection{Budget Constraint}
	
	{At step {\normalcolor $t$}, the remaining budget {\normalcolor $H_t$} couples all
		city allocations and determines the feasible set}
	\[
	\mathcal{A}(S_t)
	=
	\{a\in\mathbb{R}_+^M:
	\mathbf{1}^{\top}a\leq H_t\},
	\]
	and the remaining budget evolves as
	$ 
	H_{t+1}
	=
	H_t-\mathbf{1}^{\top}A_t .
	$ 
	Therefore, a feasible policy must satisfy
	$ 
	\operatorname{supp}\pi(\cdot|S_t)
	\subseteq
	\mathcal{A}(S_t),
	$ 
	for every decision step. This state-dependent feasible action space distinguishes our problem from standard continuous-action control and motivates the reserve-gated Beta–Dirichlet actor in Section \ref{sec:method}.
	\section{Beta-Dirichlet Soft Actor-Critic for Reliable Subsidy Allocation}
	\label{sec:method}
	\subsection{Framework Overview}
	Soft Actor-Critic (SAC) \citep{haarnoja2018sac} learns off-policy and uses entropy
	to encourage exploration.
	{Its usual coordinate-wise action bounds cannot guarantee that total spending fits
		a shared budget.}
	{SAC-SA addresses this with a reserve-gated Beta--Dirichlet actor that samples a
		spending fraction and city shares.}
	{It trains on rollouts from a learned simulator, penalizes uncertain predictions,
		and updates both the simulator and policy with a limited number of new target trajectories.}
	
	\subsection{Reserve-Gated Beta--Dirichlet Actor}
	\label{sec:beta-dirichlet}
	The main challenge is that the feasible action space depends on the remaining budget. We therefore parameterize each action by a spending fraction and city shares, avoiding post-hoc corrections of infeasible actions. {For \(H_t>0\), the ideal actor draws an interior action almost surely and its support is the closed
		feasible set. This statement describes the distribution before numerical clipping.}
	{Write any feasible action in {\normalcolor $\mathcal A(S_t)=\{a\in\mathbb
			R_+^M:\mathbf 1^\top a\leq H_t\}$} as {\normalcolor $A_t=H_tG_tP_t$}.}
	{Here {\normalcolor $G_t\in[0,1]$} is the fraction spent and {\normalcolor
			$P_t\in\Delta_M$} gives the city shares.}
	{A point on the simplex {\normalcolor $\Delta_M=\{p\in\mathbb
			R_+^M:\mathbf{1}^{\top}p=1\}$} has {\normalcolor $M$} components, and the simplex has
		dimension {\normalcolor $M-1$}.}
	
	\begin{prop}[Feasible action factorization]
		\label{prop:feasible-coverage-kdd}
		For any $H_t>0$ and any feasible action
		$a\in\mathcal A(S_t)$, there exist
		$g\in[0,1]$ and $p\in\Delta_M$ such that
		$ 
		a=H_tgp.
		$ 
		Therefore, the mapping
		$
		(g,p)\mapsto H_tgp
		$ 
		covers the entire feasible subsidy allocation space.
		Conversely, every vector of the form $H_tgp$ is feasible. If $H_1=B$
		and the remaining budget follows the stated update, every generated
		trajectory satisfies
		$\sum_{t=1}^{T}\mathbf 1^\top A_t\leq B$.
	\end{prop}
	{A Beta gate sets how much to spend, and a Dirichlet draw divides that amount among
		cities.}
	
	\textbf{Beta gate for spending decisions.}
	{Given the state, the actor draws a spending fraction}
	\[
	G_t\mid S_t\sim\mathrm{Beta}(\kappa_{1t},\kappa_{2t}),
	\]
	where the actor network maps the current state $S_t$ to positive
	parameters
	\[
	(\kappa_{1t},\kappa_{2t})
	=
	(\kappa_1(S_t;\varphi),\kappa_2(S_t;\varphi)).
	\]
	{The Beta distribution keeps {\normalcolor $G_t\in[0,1]$}, and its shape can
		represent different spending preferences.}
	{Its conditional mean}
	\[
	\mathbb{E}[G_t\mid S_t]
	=
	\frac{\kappa_{1t}}
	{\kappa_{1t}+\kappa_{2t}}
	\]
	{is the expected fraction spent.}
	{Increasing {\normalcolor $\kappa_{1t}$} relative to {\normalcolor $\kappa_{2t}$}
		favors current spending, while increasing the second relative to the first favors saving.}
	{At a fixed mean, a larger concentration {\normalcolor $\kappa_{1t}+\kappa_{2t}$}
		reduces spending variability.}
	
	\textbf{Dirichlet distribution for city-level allocation.}
	{The actor divides spending among cities by drawing shares from a Dirichlet
		distribution,}
	\[
	P_t\mid S_t\sim
	\mathrm{Dirichlet}(\mathvec{\eta}_t),
	\]
	where the actor network outputs the positive concentration parameters
	\[
	\mathvec{\eta}_t
	=
	\mathvec{\eta}(S_t;\varphi)
	=
	(\eta_{1t},\ldots,\eta_{Mt}),
	\]
	and
	$ 
	P_t\in\Delta_M
	=
	\left\{
	p\in\mathbb R_+^M:
	\mathbf{1}^{\top}p=1
	\right\}
	$
	denotes the allocation proportions across the $M$ cities. The final
	subsidy allocation is therefore constructed as
	$
	A_t=H_tG_tP_t .
	$ 
	Conditional on $S_t$, the actor samples $G_t$ and $P_t$ independently. {The Dirichlet distribution places probability directly on the
		simplex. Dirichlet policies have been used for power and portfolio
		allocation \citep{tian2022dirichlet,yang2022dirichlet}. This distribution
		matches the nonnegative city-share vector \(P_t\), whose entries sum to one.} The expected allocation
	proportion of city $m$ is
	\[
	\mathbb{E}[P_{mt}\mid S_t]
	=
	\frac{\eta_{mt}}
	{\sum_{j=1}^{M}\eta_{jt}},
	\]
	{so the expected share is city \(m\)'s concentration divided by the total across cities.} Meanwhile, the total concentration
	parameter
	$ 
	\sum_{m=1}^{M}\eta_{mt}
	$ 
	controls variability at fixed mean city shares. A larger concentration
	reduces the variance of each share around its mean.
	
	{Unlike a deterministic softmax vector, a Dirichlet actor defines
		a distribution over feasible city shares. It supports stochastic exploration
		on the simplex and provides {a tractable log density for the city-share regularizer.}}
	
	\textbf{Comparison with joint Dirichlet allocation.}
	A natural alternative is to represent both the unspent budget and
	city-level allocations using a single {$(M+1)$-component} Dirichlet
	distribution. Specifically, one may introduce an additional reserve
	component and jointly model
	\[
	(\widetilde P_{1t},\ldots,\widetilde P_{Mt},
	\widetilde P_{0t})
	\sim
	\mathrm{Dirichlet}
	(\eta_{1t},\ldots,\eta_{Mt},\eta_{0t}),
	\]
	where $\widetilde P_{0t}$ represents the reserved budget fraction and
	the remaining components represent city-level spending fractions. {In both constructions, the spending fraction and the relative city shares are independent given the
		state. The joint Dirichlet links their shape parameters.}
	The following proposition characterizes the relationship between the
	two parameterizations.
	
	\begin{prop}[Dirichlet nesting]
		\label{prop:dirichlet-nesting-kdd}
		For \(M\geq2\) and any fixed state $S_t=s$ with $H_t>0$, {consider the ideal distributions before numerical clipping, with shape parameters free
			to take any positive finite value. The action laws induced by a joint $(M+1)$-component Dirichlet over the
			cities and reserve form a strict subset of the Beta--Dirichlet action laws.} Specifically, a joint Dirichlet distribution corresponds to the
		Beta--Dirichlet factorization with the restriction
		$ 
		\kappa_{1t}
		=
		\sum_{m=1}^{M}\eta_{mt},
		\kappa_{2t}
		=
		\eta_{0t}.
		$ 
	\end{prop}
	
	At a fixed city-share law, the joint Dirichlet ties the first Beta shape to the sum of the city shapes. If $m_g=\mathbb E[G_t\mid s]$ is also held fixed, the second shape is then determined. In the full family, rescaling both Beta shapes by the same factor preserves $m_g$ while changing the variance of total spending, $H_t^2m_g(1-m_g)/(1+\kappa_{1t}+\kappa_{2t})$. When $H_t=0$ both families execute the zero action. {For example, the platform can make total spending more predictable while keeping
		both the expected spending fraction and the distribution of city shares fixed.}
	{When a platform prescribes a spending tranche \(0<c_t^{\mathrm{pace}}\le H_t\),
		it fixes \(G_t=c_t^{\mathrm{pace}}/H_t\) and need only choose the city shares.}
	
	{Another alternative samples an unconstrained Gaussian action
		and then projects it onto \(\mathcal A(S_t)\).
		Proposition~\ref{prop:projection-boundary-kdd} shows that, whenever
		infeasible proposals occur with positive probability, projection places
		positive probability on the boundary of the feasible set. The Gaussian
		proposal density and entropy therefore do not describe the executed action
		distribution. Section~\ref{sec:actor-comparison} compares this projected
		actor with the native feasible actors. Proofs of
		Propositions~\ref{prop:feasible-coverage-kdd},
		\ref{prop:dirichlet-nesting-kdd}, and
		\ref{prop:projection-boundary-kdd} are provided in
		{Appendix~\ref{app:proofs}}.}
	
	\subsection{Uncertainty-Aware Learned Simulator}
	\label{sec:simulator}
	{Because online experiments are costly and operationally constrained, we fit a
		simulator to historical logs and train the policy on synthetic trajectories.} Let $\Xi_t$ denote the stochastic response-transition variables required
	for simulator rollouts. Specifically, $\Xi_t$ includes the current
	marketplace response $Z_t$ and the next-state components that cannot be
	updated deterministically. Known quantities, such as the remaining
	budget and time index, are updated according to their deterministic
	transition rules. {At round \(q\), we fit a predictor \(\widehat\mu_q\) on the cumulative log \(\mathcal D_{q-1}\). In
		the {Synthetic} and A/A settings, weighted squared error targets the conditional mean,}
	\[
	\widehat{\mu}_q(S_t,A_t)
	\approx
	\mathbb{E}[\Xi_t|S_t,A_t].
	\]
	{Grid fits the predictor with a Smooth-L1 loss. The learned simulator \(\widehat{\mathcal M}_q\)
		combines the fitted predictor with} the deterministic state updates, a residual-path sampler,
	and the response ensemble used to estimate {simulator uncertainty}.
	
	\textbf{Residual-path bootstrap.} {For each day \(i\) in the residual log, we center the prediction
		errors separately for each period \(t\),}
	\[
	{\begin{aligned}
			r_{q,it}&=\Xi_{it}-\widehat{\mu}_q(S_{it},A_{it}),\\
			e_{q,it}&=r_{q,it}-\bar r_{q,t},
	\end{aligned}}
	\]
	{where \(\bar r_{q,t}\) is the average residual across days at period \(t\). Synthetic and A/A use
		the cumulative log and set \(\widehat{\mu}^{\mathrm{roll}}_q=\widehat{\mu}_q\). Grid uses a separate
		calibration log and adds \(\bar r_{q,t}\) to its fitted prediction at period \(t\).}
	{Each simulated episode uses one complete residual trajectory.}
	{Sampling a whole day preserves dependence across periods in the variation left
		unexplained by the observed states and actions.}
	
	\textbf{{Simulator uncertainty.}} {Residual sampling captures market fluctuations.}
	{For subsidies rarely observed in the logs, the policy may still exploit errors in
		the predicted response.}
	{We fit an ensemble of response models to bootstrap samples of historical
		trajectories and use the dispersion of their predictions to compute {the simulator uncertainty score}
		{\normalcolor $u(S_t,A_t)\geq 0$}.}
	{{Appendix~\ref{app:pessimism-scores}} gives each environment's score and scaling.}
	{The models can share a bias, and disagreement can miss errors in future
		transitions.} {Section~\ref{sec:pessimistic} uses the score to penalize simulated rewards.}
	
	\begin{algorithm}[H]
		\caption{SAC-SA policy optimization}
		\label{alg:kdd-inner}
		\begin{algorithmic}[1]
			\REQUIRE Learned simulator \(\widehat{\calM}_q\), including its initial-state/residual-path
			sampler; actor
			\(\pi_\varphi\), critics \(Q_{\psi_1},Q_{\psi_2}\), and target critics.
			\STATE Initialize a fresh synthetic replay buffer \(\calB\).
			\FOR{each synthetic episode}
			\STATE Sample an initial state and {a centered daily residual path \(e_{q,i}=(e_{q,i1},\ldots,e_{q,iT})\)}.
			\FOR{\(t=1,\ldots,T\)}
			\STATE Sample \(G_t,P_t\), execute \(A_t=H_tG_tP_t\), and construct
			{\(\wt\Xi_t=\wh\mu^{\mathrm{roll}}_q(S_t,A_t)+e_{q,it}\). Apply the benchmark's state and range
				updates to obtain \(\widetilde Z_t,S_{t+1}\). Use \(\widetilde Z_t\) in
				Equation~\eqref{eq:pessimistic-reward} and compute the simulated training reward as in
				Section~\ref{sec:pessimistic}.}
			\STATE Store
			\((S_t,A_t, {R^{\mathrm{train}}_{t}},S_{t+1},
			\delta_t^{\mathrm{term}})\) in
			\(\calB\).
			\STATE {Sample a replay minibatch. Update both critics using the Smooth-L1 loss
				in Section~\ref{sec:pessimistic}, then update the actor and target critics.}
			\ENDFOR
			\ENDFOR
			\STATE {Return the actor and critics after simulated training.}
		\end{algorithmic}
	\end{algorithm}
	
	\subsection{Pessimistic SAC-SA and Online Refinement}
	\label{sec:pessimistic}
	
	{To discourage the policy from exploiting unreliable predictions for rarely
		observed subsidies, we use the bootstrap ensemble from Section~\ref{sec:simulator} to
		penalize the simulated training reward,}
	\begin{equation}\label{eq:pessimistic-reward}
		{R_t^{\mathrm{pess}}}
		=
		\mathbf 1^\top \widetilde Z_t
		-
		\mathbf 1^\top A_t
		-
		\lambda_{\mathrm{pess}} u(S_t,A_t).    
	\end{equation}
	The first two terms give the simulated net reward. The last term penalizes
	actions for which the response models disagree. {Let \(R_t^{\mathrm{train}}\) denote the reward stored in the replay buffer. In Synthetic and A/A it
		is \(R_t^{\mathrm{pess}}\) for a simulated transition and \(R_t\) for an observed transition. Grid centers and
		rescales both rewards, then subtracts a support penalty only for simulated transitions
		({Appendix~\ref{app:pessimism-scores}}).}
	
	\textbf{SAC-SA policy optimization.} {We optimize}
	the Beta--Dirichlet actor and twin critics following the Soft
	Actor-Critic framework \citep{haarnoja2018sac,haarnoja2018sacapplications}.
	Let $Q_{\psi_1}$ and $Q_{\psi_2}$ be the critics and
	$Q_{\bar\psi_1}$ and $Q_{\bar\psi_2}$ their target networks. The
	temporal-difference target is
	\[
	y_t
	=
	{R_t^{\mathrm{train}}}+
	(1-\delta_t^{\mathrm{term}})
	\left[
	\min_{j=1,2}
	Q_{\bar\psi_j}(S_{t+1},A_{t+1})
	-
	\alpha_{\mathrm{SAC}}
	\ell^{\mathrm{city}}_{t+1}
	\right],
	\]
	where $A_{t+1}\sim\pi_\varphi(\cdot|S_{t+1})$,
	$\delta_t^{\mathrm{term}}=\mathbf 1\{t=T\}$ is the terminal indicator,
	$\ell^{\mathrm{city}}_{t}$ denotes the clipped log density of the
	Dirichlet city-share distribution, and \(\alpha_{\mathrm{SAC}}\) is the
	city-share entropy temperature.
	
	For each critic we minimize $\mathbb E[h(Q_{\psi_j}(S_t,A_t)-y_t)]$,
	where $h(d)=d^2/2$ for $|d|\le1$ and $h(d)=|d|-1/2$ otherwise. {Both replay buffers use this unit-threshold Smooth-L1 loss.} Appendix~\ref{app:sac-updates} gives the corresponding critic loss in Equation~\eqref{eq:sac-critic-loss-kdd}. With the critics fixed, the actor minimizes the following loss.
	
	\[
	\mathcal L_{\mathrm{actor}}(\varphi)
	=
	\mathbb E
	\left[
	\alpha_{\mathrm{SAC}}\ell^{\mathrm{city}}_t
	-
	\min_{j=1,2}
	Q_{\psi_j}(S_t,A_t)
	\right].
	\]
	Unlike standard SAC, which regularizes the entropy of the full action
	distribution, we only regularize the conditional city-share
	distribution. This design encourages exploration in spatial subsidy
	allocation while allowing the spending gate to be optimized directly
	through the value gradient. {Equation~\eqref{eq:beta-dirichlet-action-density} gives the full log density of an interior action
		before clipping.}
	\begin{algorithm}[H]
		\caption{Dyna-style simulator-policy learning}
		\label{alg:kdd-outer}
		\begin{algorithmic}[1]
			\REQUIRE Initial log \(\calD_0\), target environment, maximum round
			\(Q_{\mathrm{out}}\), Beta-Dirichlet actor, and twin critics.
			\FOR{\(q=1,\ldots,Q_{\mathrm{out}}\)}
			\STATE Fit \(\wh\mu_q\) on \(\calD_{q-1}\). Reconstruct the initial-state and residual-path samplers, refit
			the response bootstrap ensemble, and combine these components to obtain \(\widehat{\calM}_q\).
			\STATE Continue SAC-SA training in \(\widehat{\calM}_q\) with
			Algorithm~\ref{alg:kdd-inner} using pessimistic synthetic rewards.
			\STATE {Start collection from the simulated-training policy \(\pi_q\). Collect
				\(\calD_q^{\mathrm{new}}\) with the current behavior policy and use a separate observed buffer for
				actor--critic updates.}
			\STATE {Evaluate the retained policy, denoted by \(\pi_q^{\mathrm{eval}}\), using the action rule
				in Section~\ref{sec:protocol}.}
			\STATE Set
			\(\calD_q=\calD_{q-1}\cup\calD_q^{\mathrm{new}}\).
			\ENDFOR
		\end{algorithmic}
	\end{algorithm}
	\textbf{Dyna-style simulator-policy refinement.}
	{Simulator accuracy depends on which actions the log covers.}
	{To reduce model bias, we alternate simulated planning with limited target
		interaction \citep{sutton1990integrated}.}
	
	{From the initial log {\normalcolor $\calD_0$}, we fit {\normalcolor
			$\widehat{\calM}_1=\widehat{\calM}(\calD_0)$} and train {\normalcolor $\pi_1$} using
		pessimistic simulated rewards.}
	{Starting from \(\pi_1\), we collect a small batch \(\calD_1^{\mathrm{new}}\) of target transitions
		\((S_t,A_t,Z_t,R_t,S_{t+1})\). In Synthetic and A/A, actor--critic updates can change the behavior policy
		during collection. Grid collects the batch first, then tests the updated policy against its pre-update
		checkpoint in the learned simulator (Appendix~\ref{app:impl-grid}). In all three benchmarks the new
		trajectories enter the log for the next simulator fit.}
	
	{In round {\normalcolor $q$}, the cumulative log becomes {\normalcolor
			$\calD_q=\calD_{q-1}\cup\calD_q^{\mathrm{new}}$}.}
	{We fit {\normalcolor $\widehat{\calM}_{q+1}=\widehat{\calM}(\calD_q)$}, generate
		fresh simulated trajectories, and continue training from the previous policy parameters.}
	{The data flow across rounds is}
	\[
	\calD_{q-1}
	\rightarrow
	\widehat{\calM}_q
	\rightarrow
	\pi_q
	\rightarrow
	\calD_q^{\mathrm{new}}
	\rightarrow
	\calD_q
	\rightarrow
	\widehat{\calM}_{q+1}.
	\]
	{This procedure uses new target observations while keeping most policy optimization
		in the simulator, limiting costly interactions.}
	{Algorithm~\ref{alg:kdd-outer} summarizes the updates.}

	\paragraph[One-step bounds on expected net reward]{{One-step bounds on expected net reward.}}
	Fix a state $s$ with one spending decision left, and let $r(s,a)$ be its conditional
	expected net reward. Suppose a fitted model's expected reward $\widehat r_q$ admits
	an error envelope $b_q$ valid simultaneously for every feasible action.
	A decision maximizing $\widehat r_q-b_q$ up to $\varepsilon_{\mathrm{opt},q}$
	then loses at most $2b_q(s,a^\star)+\varepsilon_{\mathrm{opt},q}$
	relative to an optimal action $a^\star$. {Proposition~\ref{prop:one-step-extended} certifies improvement when the candidate's lower bound
		exceeds the reference action's upper bound.} {Appendix~\ref{app:one-step} proves the bound and constructs an envelope
		from held-out target rewards given a known reward range and a Lipschitz bound
		on the mean.} Corollaries~\ref{cor:value-extended} and~\ref{cor:improve-extended}
	give conditions for convergence of the one-step expected reward and for improvement over a reference allocation.
	The ensemble score in Eq.~\eqref{eq:pessimistic-reward}
	is an empirical training penalty. For several decisions, future state errors also
	affect return. Only the budget guarantee applies along every realized trajectory.

	\paragraph{Use of AI tools.}
	OpenAI Codex and DeepSeek V4 Pro were used only in a limited supporting role for the original study, mainly for checking, language polishing, formatting, {refactoring code for clarity, and improving execution speed}. The authors developed the core algorithm and research code and retain full responsibility for the paper and its reported results.

	\section{Experiments}
	\label{sec:experiments}
	
	\subsection{Experimental Setup and Baselines}
	\label{sec:protocol}
	\textbf{Protocol.} We evaluate policies on {the Synthetic, A/A, and Grid benchmarks.
		For each policy in the main comparisons, we estimate \(J(\pi)\) by averaging the
		episode net return \(\sum_{t=1}^{T} R_t\) over 2,000 target episodes}
	(Section~\ref{sec:problem-formulation}). {At evaluation, SAC-SA multiplies the remaining budget by the mean Beta spending fraction and the
		mean Dirichlet city shares.} For repeated training runs, we report the mean and sample
	standard deviation (SD) of the per-run estimates. We organize the
	experiments around four questions:
	
	\begin{itemize}
		
		\item {Does SAC-SA earn higher {episode net returns} than the one-step decision-focused
			comparator and the operational heuristics?} (Section~\ref{sec:main-results})
		
		\item {How much do pessimistic optimization and online refinement contribute to policy
			improvement?} (Section~\ref{sec:ablation-studies})
		
		\item {How does the reserve-gated Beta--Dirichlet actor compare with other stochastic
			actors and policies that enforce feasibility by projection?} (Section~\ref{sec:actor-comparison})
		
		\item {How do {episode net returns} vary across RL methods and training seeds?} (Section~\ref{sec:training-seed-robustness})
	\end{itemize}
	
	We compare SAC-SA with learning-based methods, operational heuristics,
	and a no-subsidy baseline. Let
	\(c_t^{\mathrm{pace}}=H_t/(T-t+1)\) denote an equal-paced tranche
	of the remaining budget, and let \(g_t^{\mathrm{gap}}\) denote the
	nonnegative vector of current city-level demand--supply gaps. The
	compared methods are:
	\begin{itemize}
		\item \textbf{SAC-SA:} our proposed budget-feasible method
		described in Sections~\ref{sec:beta-dirichlet}--\ref{sec:pessimistic},
		with policy and value updates following the soft actor--critic
		framework \citep{haarnoja2018sac}.
		
		\item \textbf{DFL-PTO:} {our one-step predict-then-optimize comparator draws on}
		decision-focused learning \citep{donti2017task,wilder2019melding,elmachtoub2022smart}
		and its application to subsidy allocation \citep{yang2025decisionfocused}.
		We train a score model with reward regression and a simulator-based
		decision loss. At each step we select the feasible candidate with the highest predicted
		immediate reward after subtracting the configured uncertainty penalty.
		
		\item \textbf{No Subsidy:} a passive baseline with
		\(A_t=0\) for all decision steps.
		
		\item \textbf{Uniform Pacing:} allocates the current budget tranche
		evenly across cities using
		\(A_t=c_t^{\mathrm{pace}}\mathbf{1}/M\).
		
		\item \textbf{Demand--Supply Gap Pacing:} our demand--supply balancing
		heuristic is motivated by spatial incentive allocation policies
		\citep{zhu2021meanfield,wu2022spatiotemporal}. It allocates the
		current tranche proportionally to the observed demand--supply gaps:
		$ 
		A_t=c_t^{\mathrm{pace}}
		{g_t^{\mathrm{gap}}}/
		{\mathbf{1}^{\top}g_t^{\mathrm{gap}}},
		$ 
		with uniform allocation when
		\(\mathbf{1}^{\top}g_t^{\mathrm{gap}}=0\).
		
		\item \textbf{Random Pacing:} samples one positive random weight for
		each city, normalizes the weights to sum to one, and allocates the
		current tranche according to these random proportions.
	\end{itemize}
	{All methods observe the same state information and take feasible actions in
		{\normalcolor \(\mathcal{A}(S_t)\)}.}
	{The pacing rules fix how much to spend each period, so they do not optimize the
		reserve.}
	Appendix~\ref{app:environments} gives the three data-generating processes, simulator diagnostics, and single-factor sensitivity analyses. Appendix~\ref{app:implementation} describes the training configurations.
	
	\paragraph{Additional learning baselines.}
	CQL-FT adapts conservative Q-learning \citep{kumar2020conservative} and MOPO-FT
	adapts model-based offline policy optimization \citep{yu2020mopo}.
	Both use a reserve-gated Beta--Dirichlet actor and can fine-tune on the scheduled
	target observations. SAC-Lag+Filter penalizes proposed overspending with an
	adaptive multiplier and projects the action for execution. TD3-$\Pi$net uses a
	differentiable projection specialized to the remaining-budget polytope
	\citep{grontas2026pinet}. {The \href{https://github.com/QianglinSIMON/sac-sa-reproduction-artifact/tree/main/rl-baselines}{public code repository} provides the baseline configurations.} Appendix~\ref{app:baseline-protocol} details the objectives, executed actions, and data access for these baselines.

	\subsection{Overall Performance Comparison}
	\label{sec:main-results}
	All main configurations use budget \(B=10\) and three Dyna-style refinement
	rounds. The three benchmark families are:
	\begin{itemize}
		\item \textbf{Fully synthetic {benchmark}} (\(M=6\), \(T\in\{6,12\}\)) uses a
		controlled {data-generating process (DGP)} where subsidies have diminishing returns and influence both
		current outcomes and future demand--supply dynamics. {The initial log and each new batch contain 800 and 100 days for \(T=6\),
			and 1,500 and 150 days for \(T=12\) (Appendix~\ref{app:synthetic-dgp}).}
		
		\item \textbf{Real-data-calibrated semi-synthetic {benchmark}}
		(\(M=2\), \(T\in\{6,12\}\)) {uses two 40-day A/A datasets}
		from a large ride-sharing platform, with dispatch held fixed within
		each dataset \citep{wen2025unraveling}. The recording periods differ,
		so we pair the cities by day index within each panel. We estimate
		baseline dynamics and retain
		day-level residual paths, then add a fixed diminishing-return subsidy
		intervention. {The benchmark simulates 1,000 initial days and 100 new
			days per round at \(T=6\), and 1,500 and 200, respectively, at \(T=12\).}
		{The 2,000 evaluation episodes resample the 40 paired day indices with replacement (Appendix~\ref{app:aa-dgp}).}
		
		\item \textbf{{Public-grid-calibrated city-panel benchmark}} (\(M=3\), \(T=20\))
		uses our adaptation of the public MDPOD implementation of the
		\(9\times9\) order-dispatch example in \citet{xu2018largescale}.
		We aggregate the resulting order, driver, and matching trajectories into
		a city-by-time panel and fit a neural model for no-subsidy dynamics.
		The fitted model, paired residual paths, and a fixed diminishing-return
		subsidy intervention define the controlled DGP. {The initial log contains 4,500 days, and each refinement round adds 300 (Appendix~\ref{app:public-grid-dgp}).} 
	\end{itemize}
	\begin{samepage}
		\paragraph[Ethical considerations and data access]{Ethical considerations and data access.}
		Under the platform's confidentiality terms, we used de-identified, aggregated A/A data (no PII) for our semi-synthetic experiments, complying with institutional ethics and data governance. 
		Although the benchmark code and aggregate results are public, confidentiality restrictions prevent releasing the underlying records and calibration files.
		\par
	\end{samepage}
	\begin{table}[b]
		\centering
		\caption{{Mean episode net return in the component ablation.}}\label{tab:synthetic-t6-components}
		\footnotesize
		\begin{tabular}{clccc}
			\toprule
			\(\lambda_{\mathrm{pess}}\) & Variant
			& \(q=1\) & \(q=2\) & \(q=3\) \\
			\midrule
			0 & No pessimism & 69.525 & 69.817 & 70.213 \\
			\midrule
			0.005 & SAC-SA & 69.035 & 69.001 & 70.267 \\
			& No real replay & 56.707 & 62.438 & 69.847 \\
			0.02  &  SAC-SA & 69.227 & 69.881 & \textbf{70.498} \\
			& No real replay & 56.786 & 65.649 & 69.713 \\
			0.05  &  SAC-SA & \textbf{69.883} & \textbf{70.055} & 70.295 \\
			& No real replay & 64.424 & 70.017 & 69.831 \\
			0.10  & SAC-SA & 69.443 & 69.445 & 70.341 \\
			& No real replay & 56.911 & 62.411 & 69.498 \\
			\bottomrule
		\end{tabular}
	\end{table}
		\begin{table*}[t]
		\centering
		\caption[Final-round episode net returns]{Final-round {episode net returns}. {For trained methods, we report mean \(\pm\) sample SD across five training runs.}}\label{tab:ext-baselines}
		\footnotesize
		\setlength{\tabcolsep}{3pt}
		\begin{tabular*}{\linewidth}{@{\extracolsep{\fill}}lccccc@{}}
			\toprule
			\textbf{Method} & \shortstack{\textbf{Synthetic}\\$T=6$} & \shortstack{\textbf{Synthetic}\\$T=12$} & \shortstack{\textbf{A/A}\\$T=6$} & \shortstack{\textbf{A/A}\\$T=12$} & \shortstack{\textbf{Grid}\\$T=20$} \\
			\midrule
			SAC-SA & \(\mathvec{70.12\pm0.37}\) & \(\mathvec{160.76\pm0.96}\) & \(\mathvec{158.18\pm0.61}\) & \(\mathvec{164.52\pm0.72}\) & \(893.10\pm0.90\) \\
			TD3-Feasible & \(66.93\pm0.79\) & \(155.34\pm7.10\) & \(156.15\pm1.07\) & \(161.64\pm2.33\) & \(\mathvec{897.85\pm3.34}\) \\
			TD3-Projection & \(66.80\pm0.14\) & \(144.33\pm9.87\) & \(152.38\pm9.16\) & \(132.95\pm14.86\) & \(883.62\pm11.08\) \\
			DFL-PTO & \(69.29\pm0.33\) & \(156.24\pm0.32\) & \(151.38\pm0.31\) & \(154.95\pm0.28\) & \(886.88\pm0.98\) \\
			Best operational & \(67.57\) & \(157.74\) & \(155.05\) & \(157.11\) & \(891.06\) \\
			CQL-FT & \(67.33\pm0.27\) & \(144.13\pm0.44\) & \(136.94\pm0.75\) & \(149.00\pm4.78\) & \(874.26\pm0.64\) \\
			MOPO-FT & \(69.07\pm1.35\) & \(159.74\pm0.68\) & \(157.16\pm1.11\) & \(163.47\pm1.51\) & \(890.92\pm10.26\) \\
			SAC-Lag+Filter & \(68.05\pm0.46\) & \(160.47\pm0.27\) & \(158.11\pm0.46\) & \(163.84\pm0.43\) & \(884.11\pm1.56\) \\
			TD3-$\Pi$net & \(66.62\pm0.36\) & \(144.23\pm9.69\) & \(143.70\pm10.38\) & \(136.65\pm16.30\) & \(885.67\pm12.04\) \\
			\bottomrule
		\end{tabular*}
		\par\smallskip
		\raggedright
		Bold indicates the highest reported mean in each column. The operational row takes the best mean among the four reference rules. 
		
	\end{table*}
	
\begin{figure}[t]
		\def\figurealt{Two panels show the mean episode net return of six methods over three
			training rounds for horizons six and twelve. Beta-Dirichlet SAC-SA has the
			highest mean in each round.}
		\centering
		\includegraphics[alt={\figurealt},width=\columnwidth]{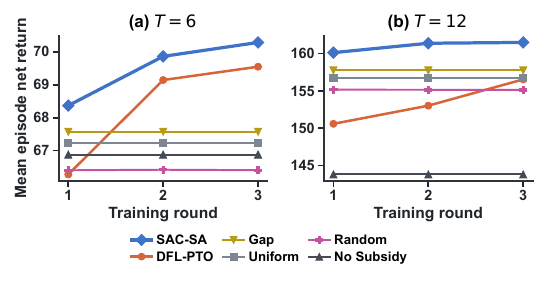}
		\caption{Mean {episode net return} {by round on the fully synthetic benchmark}.}
		\Description{\figurealt}
		\label{fig:synthetic-round-trajectories}
	\end{figure}

\begin{figure}[t]
		\def\figurealt{Two panels show the mean episode net return of six methods over three
			training rounds for horizons six and twelve.}
		\centering
		\includegraphics[alt={\figurealt},width=\columnwidth]{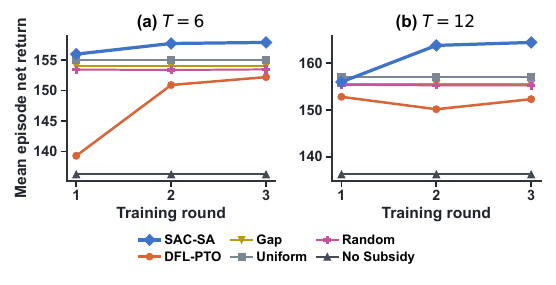}
		\caption{Mean {episode net return} {by round on the real-data-calibrated semi-synthetic benchmark}.}
		\Description{\figurealt}
		\label{fig:aa-round-trajectories}
	\end{figure}

\begin{figure}[t]
		\def\figurealt{The mean episode net return of six methods over three training rounds in
			the public-grid-calibrated city-panel benchmark.}
		\centering
		\includegraphics[alt={\figurealt},width=\columnwidth]{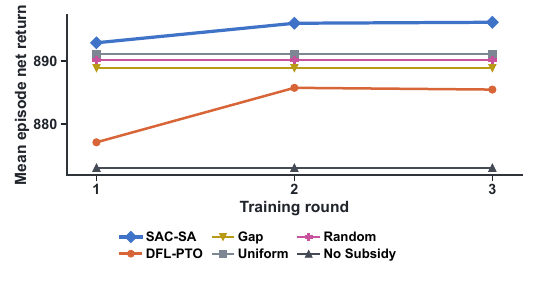}
		\caption{Mean {episode net return} {by round on the
				public-grid-calibrated city-panel benchmark}.}
		\Description{\figurealt}
		\label{fig:public-grid-round-trajectories}
	\end{figure}

	{Figures~\ref{fig:synthetic-round-trajectories}--\ref{fig:public-grid-round-trajectories} show
		{mean episode net returns at the end of each round}. Each learned-method curve follows one training run, with 2,000 evaluation episodes per
		point. In the {Synthetic} and A/A settings, SAC-SA uses its current batch for replay before evaluation. DFL-PTO
		fits only on batches from earlier rounds. By \(q=3\), the two policies have therefore used three and two new
		batches, respectively. The four reference rules are fixed. Grid also screens candidate policies in its
		simulator (Appendix~\ref{app:impl-grid}). Table~\ref{tab:ext-feedback} compares SAC-SA and model-free SAC
		at matched numbers of new training episodes, including zero.}
	
	{In all five settings, SAC-SA's {final mean episode net return} exceeds both its first-round
		mean and the final means of the other methods in
		Figures~\ref{fig:synthetic-round-trajectories}--\ref{fig:public-grid-round-trajectories}.}
	{Among the methods plotted, SAC-SA leads in every round except the first
		{A/A} {\normalcolor \(T=12\)} round, where Uniform Pacing leads.}
	{DFL-PTO improves from the first to the final round in four settings.}
	{Section~\ref{sec:training-seed-robustness} also compares SAC-SA with constrained
		and offline-to-online RL baselines.}

	\subsection{Effect of Pessimism and Online Refinement}
	\label{sec:ablation-studies}
	
	{In the {Synthetic} {\normalcolor \(T=6\)} ablation, all variants share the
		DGP, {initial log, interaction budget, training seed}, actor--critic architecture, and evaluation episodes.}
	\begin{itemize}
		\item \textbf{SAC-SA:} the full configuration, evaluated at
		\(\lambda_{\mathrm{pess}}=0.005\), \(0.02\), \(0.05\), and \(0.10\).
		\item \textbf{No pessimism:} sets
		\(\lambda_{\mathrm{pess}}=0\) while keeping simulator rollouts,
		residual-path bootstrap, and real replay unchanged.
		\item \textbf{No real replay:} removes actor--critic updates using
		newly collected transitions. This variant is retrained separately
		for each nonzero \(\lambda_{\mathrm{pess}}\).
	\end{itemize}
	
	{In Table~\ref{tab:synthetic-t6-components}, each nonzero penalty gives a higher
		final-round mean than no pessimism.}
	{The largest final gain occurs at {\normalcolor $\lambda_{\mathrm{pess}}=0.02$},
		and only {\normalcolor $\lambda_{\mathrm{pess}}=0.05$} improves on no pessimism in every
		round.}
	{At each nonzero penalty, replaying observed transitions gives a higher mean in
		every round than omitting those updates.}
	{The gain is larger in the first round than in the last.}
	{Appendix~\ref{app:component-ablations} reports paired Monte Carlo intervals
		for each penalty and round in Table~\ref{tab:synthetic-t6-component-gaps}.} {{Both variants collect trajectories and refit the simulator. Enabling observed replay can change
			subsequent actions and logs, so this comparison measures its overall effect across rounds.}}
	Appendix~\ref{app:mechanism-results} examines sensitivity to penalty strength and bootstrap ensemble size.

	\subsection{Actor Parameterization Comparisons}
	\label{sec:actor-comparison}	
		\begin{figure}[b]
		\def\figurealt{Two panels compare Beta-Dirichlet, Beta-Logistic-Normal,
			Direct Dirichlet, Direct Logistic-Normal, and Gaussian Projection actors.}
		\centering
		\begin{minipage}[t]{0.485\columnwidth}
			\centering
			\includegraphics[alt={Boxplots of final-round episode net return for the five actors},
			width=\linewidth,
			trim=0 218bp 0 0,
			clip
			]{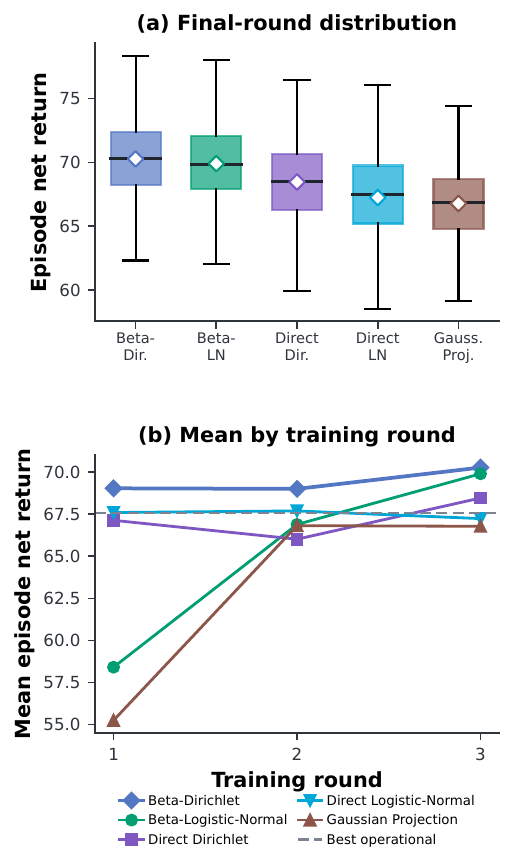}
		\end{minipage}\hfill
		\begin{minipage}[t]{0.485\columnwidth}
			\centering
			\includegraphics[alt={Mean episode net return by training round for the five actors},
			width=\linewidth,
			trim=0 0 0 188bp,
			clip
			]{synthetic_t6_actor_parameterization_column.pdf}
		\end{minipage}
		\caption[Actor comparison on Synthetic \(T=6\)]{Actor comparison {on Synthetic} \(T=6\). Panel (a) shows the distribution of episode net
			returns. Diamonds mark means and horizontal lines mark medians.}
		\Description{\figurealt}
		\label{fig:synthetic-t6-actor-comparison}
	\end{figure}

	{We train each of the five actors once on Synthetic {\normalcolor $T=6$} and
		evaluate them on the same 2,000 target-DGP episodes.}
	{Their initial action distributions can differ across parameterizations.}
	\begin{itemize}
		\item \textbf{Beta-Dirichlet:} a Beta spending gate with Dirichlet city
		shares.
		\item \textbf{Beta-Logistic-Normal:} the same spending gate with
		logistic-normal city shares.
		\item \textbf{Direct Dirichlet:} a single Dirichlet distribution over city
		subsidies and the unspent budget.
		\item \textbf{Direct Logistic-Normal:} one logistic-normal distribution
		over city subsidies and the unspent budget.
		\item \textbf{Gaussian Projection:} a Gaussian action followed by
		Euclidean projection onto the feasible budget set.
	\end{itemize}
	{The factorized actors regularize the log density of the relative city shares. The direct actors
		regularize the full vector of city and reserve shares. Gaussian Projection regularizes its proposal before
		projection. At evaluation, the logistic-normal actors transform the mean of their Gaussian latent variables.
		The comparison therefore reflects each complete actor design.}
	{Propositions~\ref{prop:dirichlet-nesting-kdd} and
		\ref{prop:projection-boundary-kdd} describe the underlying distributional differences.} In Figure~\ref{fig:synthetic-t6-actor-comparison}, Beta-Dirichlet has the
	highest mean {episode net return} of the five actors in each round. Both factorized
	actors have higher means than their direct counterparts in the final round.
	For the logistic-normal pair, the direct actor has the higher mean in the
	first two rounds. {With the same initial action law and similar actor sizes, learning
		\(\kappa_{1t}\) separately from the city-share concentrations yields a higher
		final-round {mean episode net return} in all five seed pairs (Appendix~\ref{app:component-ablations}).}
	
	\subsection{Robustness and More RL Baselines}
	\label{sec:training-seed-robustness}
	
	Table~\ref{tab:ext-baselines} compares final-round {episode net returns} across five
	settings at $B=10$. TD3-Feasible and TD3-Projection use the same TD3 update
	\citep{fujimoto2018td3}. TD3-Feasible uses a softmax to divide the remaining
	budget among the cities and a reserve. TD3-Projection projects its proposed
	allocation onto the feasible budget set. The comparison also includes CQL-FT,
	MOPO-FT, SAC-Lag+Filter and TD3-$\Pi$net. SAC-SA has the highest mean {episode net
		return} at both horizons {on Synthetic and A/A}. On Grid,
	TD3-Feasible has the highest mean, followed by SAC-SA. {Appendix~\ref{app:coverage-results}
		extends the {Synthetic} comparison with TD3-Feasible to 48 cities.}
	
	{Figure~\ref{fig:fixed-dgp-training-seeds} tracks mean episode net return over
		three rounds at $T=6$. Within each benchmark, the five runs share the target environment,
		initial log and random draws for collection and evaluation. SAC-SA's mean rises from the
		first to the final round on both benchmarks. In the final round SAC-SA outperforms both TD3 variants
		in all five Synthetic runs and four of five A/A runs (Table~\ref{tab:td3-seed-level}).}
	
	\paragraph[Limited target feedback]{{Limited target feedback.}}
	{With the same 1,500 logged days in A/A \(T=12\), SAC-SA earns a mean {episode net
			return} of \(162.07\) before any new target training, compared with \(153.56\) for
		model-free SAC. After 600 new training days the gap narrows to \(1.42\), and its
		paired 95\% \(t\) interval across five training seeds includes zero
		(Table~\ref{tab:ext-feedback}).}
	
	{After a hidden transition shift in Synthetic \(T=6\), SAC-SA and its
		no-real-replay variant both refit the simulator. Replaying the observed
		trajectories also improves {mean episode net return} at 100 and 200 new episodes
		(Table~\ref{tab:ext-adapt}).}
	
	\section{Conclusions}
	\label{sec:conclusion}
	We introduce SAC-SA for dynamic subsidy allocation under a shared budget. Its Beta--Dirichlet actor separates total spending from city shares, ensuring feasibility without projection. {We prove pathwise budget feasibility and compare the actor's distribution with
		those of joint Dirichlet and projected Gaussian policies.} SAC-SA achieves the highest mean {episode net return} in most tested settings. {The A/A data capture only background market dynamics.} {In both the A/A and {Grid} benchmarks, the intervention model specifies the
		subsidy effects.} {Our results apply to those models and the tested feedback budgets.} {Validation in live markets requires intervention data.}

\begin{acks}
We thank the reviewers, the Area Chair, and the Senior Area Chair for their constructive feedback, which helped improve this manuscript. Yingying Zhang's research was supported by the
		\grantsponsor{nsfc}{National Natural Science Foundation of China}{}
		(Grant No.~\grantnum{nsfc}{12471280})
		and the
		\grantsponsor{moe-china}{Fundamental and Interdisciplinary Disciplines Breakthrough Plan of the Ministry of Education of China}{}
		(Grant No.~\grantnum{moe-china}{JYB2025XDXM904}). The research of Qianglin Wen and Niansheng Tang was supported by the
		\grantsponsor{national-key-rd-china}{National Key Research and Development Program of China}{}
		(Grant No.~\grantnum{national-key-rd-china}{2022YFA1003701}). Ting Li's research was supported by the
		\grantsponsor{nsfc}{National Natural Science Foundation of China}{}
		(Grant No.~\grantnum{nsfc}{12571304})
		and the
		\grantsponsor{shanghai-pujiang}{Shanghai Pujiang Program}{}
		(Grant No.~\grantnum{shanghai-pujiang}{24PJIC030}).
\end{acks}
	
		\bibliographystyle{ACM-Reference-Format}
	\bibliography{main-refs}
	\appendix
	\section{Data-Generating Processes (DGPs)}
	\label{app:environments}
	
	This appendix specifies the three controlled evaluation DGPs and reports the
	simulator diagnostics and single-factor sensitivity analyses for each setting.
	
	\subsection{Fully Synthetic DGP}
	\label{app:synthetic-dgp}
	
	For day \(i\), city \(m\), and interval \(t\), let
	\(X_{imt}\), \(Y_{imt}\), \(C_{imt}\), \(O_{im}\), and \(Z_{imt}\)
	denote the transformed demand indicator, transformed supply indicator, city
	context, day--city exogenous covariate, and response score, respectively.
	Define \(\sigma(x)=(1+\exp(-x))^{-1}\),
	\(N^{\mathrm{match}}_{imt}=\min(X_{imt},Y_{imt})\),
	\(U_{imt}=(X_{imt}-Y_{imt})_+\), and
	\begin{equation}
		\begin{aligned}
			h(a)&=0.10\log(1+a/0.10),\\
			g_{imt}&=0.10+1.90\,\sigma\{6(U_{imt}-0.50)\}.
		\end{aligned}
		\label{eq:synthetic-response-transform}
	\end{equation}
	The controlled transition and response equations are
	\begin{align}
		X_{im,t+1}
		&=\alpha^X_t+\phi^X_tX_{imt}+\lambda^X_tC_{imt}\nonumber\\
		&\quad+0.75\gamma^X_th(A_{imt})g_{imt}
		+\epsilon^{X,\mathrm{tr}}_{im,t+1},\nonumber\\
		Y_{im,t+1}
		&=\alpha^Y_t+\phi^Y_tY_{imt}+\phi^U_tU_{imt}
		+\lambda^Y_tC_{imt}\nonumber\\
		&\quad+0.90\gamma^Y_th(A_{imt})g_{imt}
		+\epsilon^{Y,\mathrm{tr}}_{im,t+1},\nonumber\\
		C_{im,t+1}
		&=\alpha^C_t+\rho^C_tC_{imt}+\chi^C_tO_{im}
		+\epsilon^{C,\mathrm{tr}}_{im,t+1},\nonumber\\
		Z_{imt}
		&=\alpha^Z_t+\beta^O_tO_{im}+\beta^1_tN^{\mathrm{match}}_{imt}\nonumber\\
		&\quad+\beta^2_tU_{imt}+\beta^C_tC_{imt}
		+\gamma^Z_th(A_{imt})g_{imt}\nonumber\\
		&\quad-0.03A_{imt}^2+\epsilon^Z_{imt}.
		\label{eq:synthetic-dgp}
	\end{align}
	The random noises in the three state equations are mutually independent and
	satisfy
	\[
	\begin{aligned}
		\epsilon^{X,\mathrm{tr}}_{im,t+1}
		&\stackrel{\mathrm{i.i.d.}}{\sim}\mathcal N(0,0.10^2),\\
		\epsilon^{Y,\mathrm{tr}}_{im,t+1}
		&\stackrel{\mathrm{i.i.d.}}{\sim}\mathcal N(0,0.10^2),\\
		\epsilon^{C,\mathrm{tr}}_{im,t+1}
		&\stackrel{\mathrm{i.i.d.}}{\sim}\mathcal N(0,0.08^2).
	\end{aligned}
	\]
	The response noise is correlated over time.  For each day-city pair,
	\[
	\begin{aligned}
		\mathvec{\epsilon}^{Z}_{im}
		&=(\epsilon^Z_{im1},\ldots,\epsilon^Z_{imT})^\top,\\
		\mathvec{\epsilon}^{Z}_{im}
		&\sim\mathcal N(\mathbf 0,\mathvec{\Sigma}_Z),\\
		(\mathvec{\Sigma}_Z)_{ts}
		&=0.015(0.5)^{|t-s|},
	\end{aligned}
	\]
	and these noise paths are independent across \((i,m)\) and independent of
	the state-equation noises.
	Thus, the intervention is zero at \(A_{imt}=0\), has diminishing marginal
	returns, and changes both immediate response and future state.  The quadratic
	term discourages excessive city-level spending; the objective also subtracts
	the subsidy cost.
	
	For each day-city pair, we draw
	\(O_{im}\stackrel{\mathrm{i.i.d.}}{\sim}\mathcal N(0,1)\) once and hold it
	fixed over all \(T\) intervals of that day.  The initial states are
	\[
	\begin{aligned}
		X_{im1}&=\alpha^X_1+0.15O_{im}+\epsilon^{X,0}_{im},
		&\epsilon^{X,0}_{im}&\stackrel{\mathrm{i.i.d.}}{\sim}\mathcal N(0,0.10^2),\\
		Y_{im1}&=\alpha^Y_1+0.10O_{im}+\epsilon^{Y,0}_{im},
		&\epsilon^{Y,0}_{im}&\stackrel{\mathrm{i.i.d.}}{\sim}\mathcal N(0,0.10^2),\\
		C_{im1}&=\alpha^C_1+0.10O_{im}+\epsilon^{C,0}_{im},
		&\epsilon^{C,0}_{im}&\stackrel{\mathrm{i.i.d.}}{\sim}\mathcal N(0,0.08^2).
	\end{aligned}
	\]
	These initial-state noises are mutually independent and independent of
	\(O_{im}\) and all subsequent random noises.  At the beginning of a
	run, every interval-specific coefficient is drawn independently from the
	uniform distributions below.  The coefficient paths are shared across cities and fixed throughout all generated days and policy evaluations within each run.
	
	Write \(\mathcal U(a,b)\) for the continuous uniform distribution on
	\([a,b]\), and define the half-day regime
	\(r^{\mathrm{half}}(t)=1+\mathbf 1\{t>T/2\}\).  For each
	\(\theta\in\{\alpha^X,\alpha^Y,\alpha^Z,\gamma^X,\gamma^Y,
	\gamma^Z,\beta^1,\beta^2\}\), independently draw
	\[
	\theta_t\sim\mathcal U(
	\ell_{\theta,r^{\mathrm{half}}(t)},u_{\theta,r^{\mathrm{half}}(t)})
	=
	\begin{cases}
		\mathcal U(\ell_{\theta,1},u_{\theta,1}), & t\le T/2,\\
		\mathcal U(\ell_{\theta,2},u_{\theta,2}), & t>T/2,
	\end{cases}
	\]
	where the regime-specific bounds are
	\[
	\begin{array}{c@{\quad}c@{\quad}c}
		\theta & [\ell_{\theta,1},u_{\theta,1}]
		& [\ell_{\theta,2},u_{\theta,2}]\\
		\alpha^X & [0.35,0.60] & [0.70,1.00]\\
		\alpha^Y & [0.20,0.45] & [0.50,0.78]\\
		\alpha^Z & [1.20,1.55] & [1.45,1.85]\\
		\gamma^X & [-0.03,0.25] & [0.10,0.40]\\
		\gamma^Y & [-0.03,0.28] & [0.12,0.42]\\
		\gamma^Z & [1.35,3.30] & [3.30,6.00]\\
		\beta^1 & [0.25,0.45] & [0.45,0.75]\\
		\beta^2 & [0.05,0.15] & [0.12,0.25]
	\end{array}
	\]
	
	For \(t\in\{1,\ldots,T\}\), define the time-block map
	\[
	b:\{1,\ldots,T\}\to\{1,2,3,4\},\qquad
	b(t)=\min\left\{4,\,
	1+\left\lfloor\frac{4(t-1)}{T}\right\rfloor\right\}.
	\]
	This map partitions the ordered intervals into four consecutive blocks whose
	lengths differ by at most one.  For \(V\in\{X,Y,U\}\), the persistence
	coefficient at each interval is sampled independently as
	\[
	\phi^V_t\sim\mathcal U
	\bigl(\bar\phi^V_{b(t)}-\delta_V,
	\bar\phi^V_{b(t)}+\delta_V\bigr).
	\]
	The block centers and uniform half-widths are
	\[
	\begin{aligned}
		\bar\phi^X&=(0.35,0.62,0.55,0.60),& \delta_X&=0.04,\\
		\bar\phi^Y&=(0.40,0.58,0.50,0.65),& \delta_Y&=0.04,\\
		\bar\phi^U&=(0.03,0.08,0.05,0.10),& \delta_U&=0.02,
	\end{aligned}
	\]
	Thus, for example, \(\phi^X_t\sim\mathcal U(0.58,0.66)\) in the second
	block.  The remaining coefficients are independently sampled at each
	interval as
	\[
	\begin{aligned}
		\alpha^C_t&\sim\mathcal U(-0.05,0.08),&
		\rho^C_t&\sim\mathcal U(0.45,0.65),\\
		\lambda^X_t,\lambda^Y_t&\sim\mathcal U(0.02,0.06),&
		\chi^C_t&\sim\mathcal U(0.04,0.10),\\
		\beta^O_t&\sim\mathcal U(0.08,0.18),&
		\beta^C_t&\sim\mathcal U(0.03,0.08).
	\end{aligned}
	\]
	
	To create the initial logs, one rule is sampled from a fixed set at the start
	of each day.  The set covers zero, low, medium, high, and full spending, with
	uniform, gap-based, random, concentrated, sparse, smooth, and middle- or
	late-day allocation patterns.  All logging decisions are based only on information available at the current interval.
	
	\subsubsection{Simulator diagnostics}
	\label{app:synthetic-diagnostics}
\begin{figure*}[t]
		\def\figurealt{Three panels compare overall and worst-interval response
			R-squared and the policy-rollout value gap over three rounds.}
		\centering
		\includegraphics[alt={\figurealt},width=\textwidth]{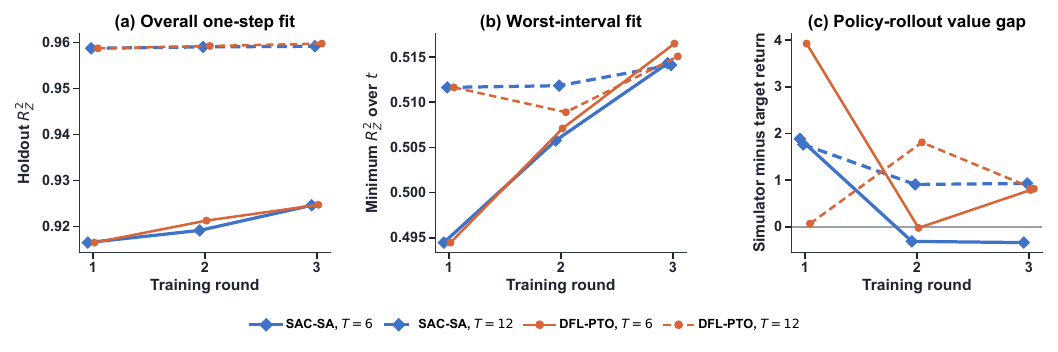}
		\caption{Simulator diagnostics for the fully synthetic settings:
			(a) overall holdout fit, (b) worst-interval fit, and (c) policy-rollout
			value gap.}
		\Description{\figurealt}
		\label{fig:synthetic-simulator-diagnostics}
	\end{figure*}

	Figure~\ref{fig:synthetic-simulator-diagnostics} reports three complementary
	diagnostics for the fully synthetic main settings.  They are computed
	separately for the simulator updated by each learning method.
	
	\textbf{One-step fit.}
	Let $\mathcal H$ be the one-step holdout set fixed across rounds, and let
	$\widehat Z_{imt}^{(q)}$ denote the predicted response for held-out day $i$,
	city $m$, and interval $t$.  Panel~(a) pools all response entries in
	$\mathcal H$ and reports
	\begin{equation}
		R_{Z,q}^2
		=1-\frac{\sum_{(i,m,t)\in\mathcal H}
			(\widehat Z_{imt}^{(q)}-Z_{imt})^2}
		{\sum_{(i,m,t)\in\mathcal H}
			(Z_{imt}-\overline Z_{\mathcal H})^2},
		\label{eq:appendix-holdout-r2}
	\end{equation}
	where $\overline Z_{\mathcal H}$ is the mean response over the fixed holdout
	set.  Panel~(b) recomputes
	Equation~\eqref{eq:appendix-holdout-r2} within each interval and reports the
	smallest resulting value, \(R_{Z,q}^{2,\min}:=\min_t R_{Z,q,t}^2\).  Thus
	panel~(a) measures {pooled one-step} response fit,
	whereas panel~(b) exposes the least accurately predicted interval.
	
	\textbf{Policy-rollout value gap.}
	{For each learned method, let \(\pi_q^{\mathrm{eval}}\) denote its round-end evaluation policy.
	Panel~(c) reports}
	\begin{equation}
		\Delta_{q}^{\mathrm{roll}}
		=\overline{\wh J}_{q}({\pi_q^{\mathrm{eval}}})
		-\overline J({\pi_q^{\mathrm{eval}}}),
		\label{eq:appendix-rollout-gap}
	\end{equation}
	where the two terms are Monte Carlo estimates of the policy's expected episode net return
	in the learned simulator and target DGP, respectively. Both use the reward
	defined in Section~\ref{sec:problem-formulation}. A positive
	gap means that the simulator overestimates the policy return in this
	diagnostic; a negative gap means that it underestimates the return.  Unlike
	the one-step statistic, the two returns use separate simulator-validation and
	target-evaluation streams and are not paired episode by episode.  This
	quantity nevertheless reflects error accumulated over a complete policy
	trajectory.  It is a descriptive calibration diagnostic, not a formal error
	bound.
	
	The pooled one-step fit is high, whereas the worst-interval fit is markedly
	lower.  The largest positive rollout gap occurs for DFL-PTO at \(T=6\) in
	round~1; most later gaps are closer to zero.  Thus, {pooled one-step} fit,
	worst-interval fit, and full-rollout value error provide different information
	and should be read together.
	
	\subsubsection{Single-factor sensitivity}
	\label{app:synthetic-sensitivity}
\begin{figure*}[t]
		\def\figurealt{Eight panels show mean episode net return for six methods over three
			rounds while varying one experimental factor at a time.}
		\centering
		\includegraphics[alt={\figurealt},width=\textwidth]{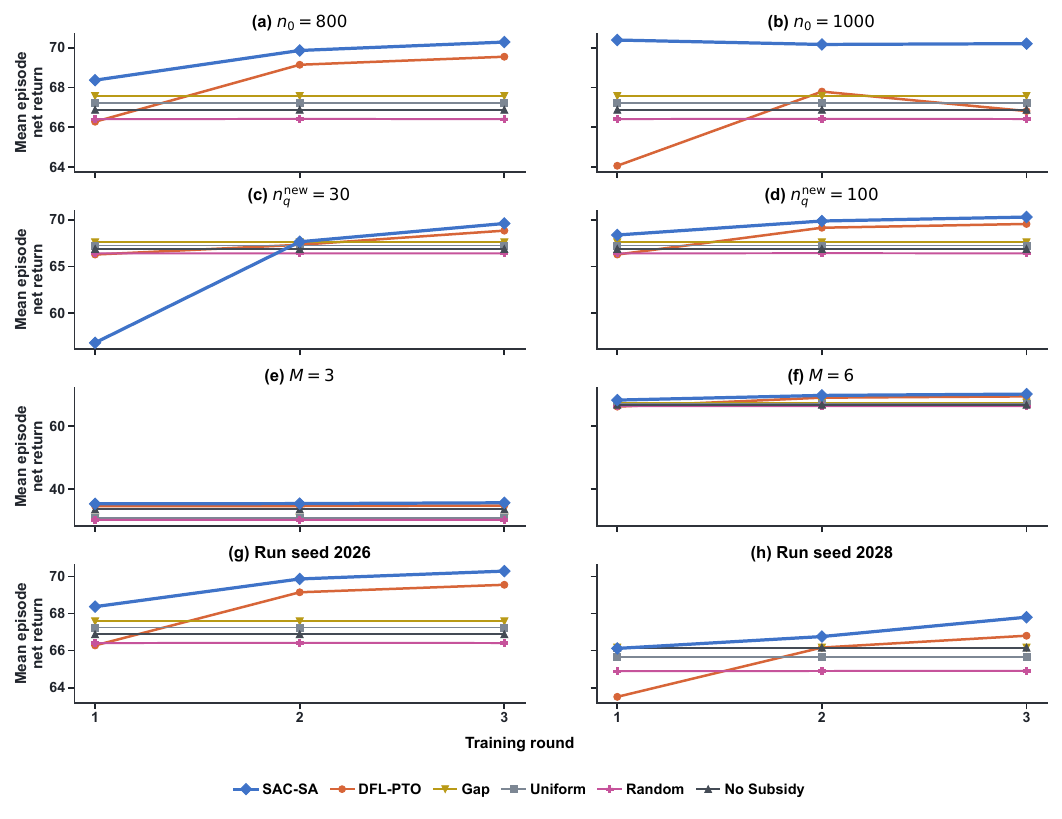}
		\caption{{Mean episode net return by round} for the fully synthetic \(T=6\)
			single-factor analysis.}
		\Description{\figurealt}
		\label{fig:synthetic-t6-sensitivity-trajectories}
	\end{figure*}

	We first vary one factor around the fully synthetic \(T=6\) main setting in
	Section~\ref{sec:main-results}.  The fixed
	setting is \(M=6\), \(B=10\),
	\(n_0=800\), \(n_q^{\mathrm{new}}=100\), and run seed 2026.  We test two values
	per factor: 800 and 1000 for \(n_0\), 30 and 100 for
	\(n_q^{\mathrm{new}}\), 3 and 6 for \(M\), and run seeds 2026 and 2028.
	Each row of Figure~\ref{fig:synthetic-t6-sensitivity-trajectories} changes only the
	named factor.
	All other simulator and policy-training settings match the main experiment.
	The run seed jointly determines the synthetic-DGP draw, logged data, training
	randomness, and evaluation episodes; this sweep is therefore distinct from the
	fixed-DGP training-seed analysis in Appendix~\ref{app:training-seeds}.
	
	Among the methods shown, SAC-SA has the highest final-round mean in all eight panels. Its mean
	generally improves over rounds; under the larger initial log, it starts high
	and remains nearly flat.  Across the tested initial-log sizes, per-round
	new-data amounts, city counts, and run seeds, SAC-SA remains the final-round
	leader.

	\subsection{Real-Data-Calibrated Semi-Synthetic DGP}
	\label{app:aa-dgp}
	
	The two A/A panels cover 40 days each. The hourly panel (24 intervals per
	day) was collected in May--June 2019 and the half-hourly panel (48 intervals
	per day) in December 2018--January 2019 \citep{wen2025unraveling}.
	We match day \(i\) in one city to day \(i\) in the other for
	\(i=1,\ldots,40\). We sum consecutive intervals within each
	city: groups of four and eight give \(T=6\), while groups of two and four
	give \(T=12\).
	{The interval totals are ride requests \(X\), driver online time \(Y\), and gross merchandise value
	(GMV) \(Z\).}  The fixed feature \(O_m\) is city \(m\)'s mean GMV, standardized
	across the two cities.
	
	For each city \(m\) and interval \(t\), we fit separate OLS regressions for
	response and next-interval demand and supply.  Each regression uses an
	intercept, current demand, and current supply.  Writing the fitted linear
	functions as \(\widehat f^Z_{mt}\), \(\widehat f^X_{mt}\), and
	\(\widehat f^Y_{mt}\), the no-subsidy dynamics are
	\begin{equation}
		\begin{aligned}
			Z^0_{imt}
			&=\widehat f^Z_{mt}(X_{imt},Y_{imt})
			+\epsilon^Z_{imt},\\
			X^0_{im,t+1}
			&=\widehat f^X_{mt}(X_{imt},Y_{imt})
			+\epsilon^X_{imt},\\
			Y^0_{im,t+1}
			&=\widehat f^Y_{mt}(X_{imt},Y_{imt})
			+\epsilon^Y_{imt}.
		\end{aligned}
		\label{eq:aa-baseline-dynamics}
	\end{equation}
	The last two equations apply for \(t<T\).  Because each city--interval
	regression has only 40 observations, some fitted baseline equations are weak;
	they define a controlled benchmark and are not interpreted structurally.
	For each simulated episode, we sample one of the 40 day indices with
	replacement. For each city we take its initial state and complete OLS
	residual paths at that index. This preserves each city's observed
	within-day dependence. Any cross-city association in these draws reflects
	the index pairing. The records cannot identify contemporaneous cross-city
	shocks.
	
	The main settings use daily budget \(B=10\), with the remaining-budget update
	defined in Section~\ref{sec:problem-formulation}.  Let \(s_C\) be the 75th
	percentile of the positive values of \(X-Y\) in the 40-day panel. {The difference \(X-Y\) is an imbalance index on the two recorded scales.} We
	reuse
	the concave subsidy transform \(h\) in
	Equation~\eqref{eq:synthetic-response-transform}, but apply the logistic
	multiplier to the standardized gap:
	\begin{equation}
		\begin{aligned}
			C_{imt}&=\frac{(X_{imt}-Y_{imt})_+}{s_C},\\
			g(C_{imt})&=0.10+1.90\sigma\{6(C_{imt}-0.50)\}.
		\end{aligned}
		\label{eq:aa-intervention-components}
	\end{equation}
	The intervention coefficients are fixed by calibration rather than sampled.
	Let
	\(\widetilde\gamma_t=0.75+0.50(t-1)/(T-1)\), and let
	\((\bar X_{mt},\bar Y_{mt})\) be the 40-day mean path.  A reference gap rule
	allocates \(B_{\mathrm{ref}}=10\) over all city--interval pairs in proportion
	to \((\bar X_{mt}-\bar Y_{mt})_+\), producing
	\(A^{\mathrm{gap}}_{mt}\).  Define
	\[
	U_{\mathrm{raw}}
	=\sum_{m=1}^{M}\sum_{t=1}^{T}
	\widetilde\gamma_t
	h(A^{\mathrm{gap}}_{mt})
	g\left(\frac{(\bar X_{mt}-\bar Y_{mt})_+}{s_C}\right).
	\]
	Then, for every city \(m\),
	\[
	\begin{aligned}
		\gamma^Z_{mt}
		&=\operatorname{clip}_{[0.05,10]}
		\left(\frac{1.4B_{\mathrm{ref}}}{U_{\mathrm{raw}}}
		\widetilde\gamma_t\right),\\
		\gamma^X_{mt}&=0.60\gamma^Z_{mt},
		&\gamma^Y_{mt}&=0.85\gamma^Z_{mt}.
	\end{aligned}
	\]
	The controlled intervention is
	\begin{equation}
		\begin{aligned}
			Z_{imt}
			&=Z^0_{imt}+\gamma^Z_{mt}h(A_{imt})g(C_{imt})
			-0.03A_{imt}^2,\\
			X_{im,t+1}
			&=X^0_{im,t+1}+\gamma^X_{mt}h(A_{imt})g(C_{imt}),\\
			Y_{im,t+1}
			&=Y^0_{im,t+1}+\gamma^Y_{mt}h(A_{imt})g(C_{imt}).
		\end{aligned}
		\label{eq:aa-controlled-dgp}
	\end{equation}
	The transition equations apply for \(t<T\).  Because the short-panel
	regressions are used recursively, they can occasionally produce negative or
	implausibly large values outside the observed range.  We therefore clip
	demand, supply, and response to broad ranges calibrated from the observed
	panel. The intervention is zero
	at zero subsidy and has diminishing marginal effect.  It is a controlled
	benchmark mechanism, not an estimate of subsidy effects in the A/A records.
	
	\subsubsection{Simulator diagnostics}
	\label{app:semi-diagnostics}
\begin{figure*}[t]
		\def\figurealt{Three panels compare overall and worst-interval response
			R-squared and the policy-rollout value gap over three rounds.}
		\centering
		\includegraphics[alt={\figurealt},width=\textwidth]{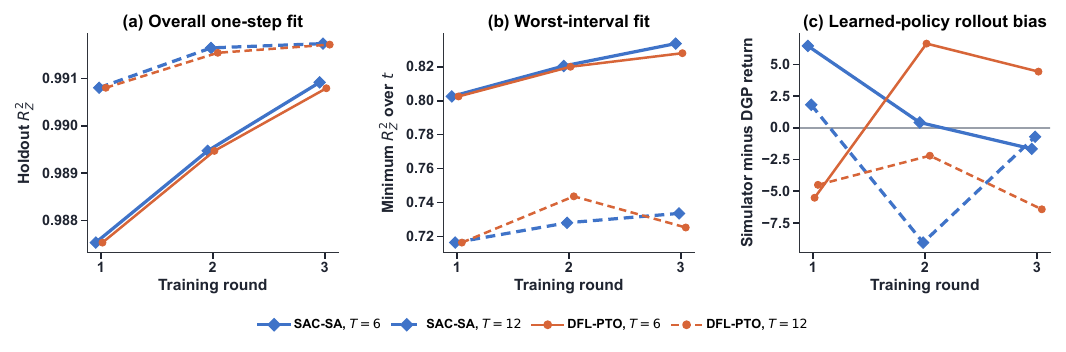}
		\caption{Simulator diagnostics for the real-data-calibrated settings, using
			the three metrics in Figure~\ref{fig:synthetic-simulator-diagnostics}.}
		\Description{\figurealt}
		\label{fig:aa-simulator-diagnostics}
	\end{figure*}

	Figure~\ref{fig:aa-simulator-diagnostics} reports the same three diagnostics
	as Appendix~\ref{app:synthetic-diagnostics} for the \(T=6\) and \(T=12\)
	main settings: overall one-step response fit, worst-interval response fit,
	and the learned-policy rollout value gap.  The metrics are defined in
	Equations~\eqref{eq:appendix-holdout-r2}
	and~\eqref{eq:appendix-rollout-gap}.
	
	The overall one-step fit is high, whereas the worst-interval fit is lower.
	The rollout gaps also vary across rounds and methods.  In the final round,
	the SAC-SA simulator and controlled-DGP values are close for both horizons,
	but some earlier SAC-SA and DFL-PTO gaps are larger.  This again shows why
	one-step fit and full-policy rollout calibration should be checked together.
	
	\subsubsection{Single-factor sensitivity}
	\label{app:semi-sensitivity}
\begin{figure*}[t]
		\def\figurealt{Eight panels show mean episode net return for six methods over three
			rounds while varying one experimental factor at a time.}
		\centering
		\includegraphics[alt={\figurealt},width=\textwidth]{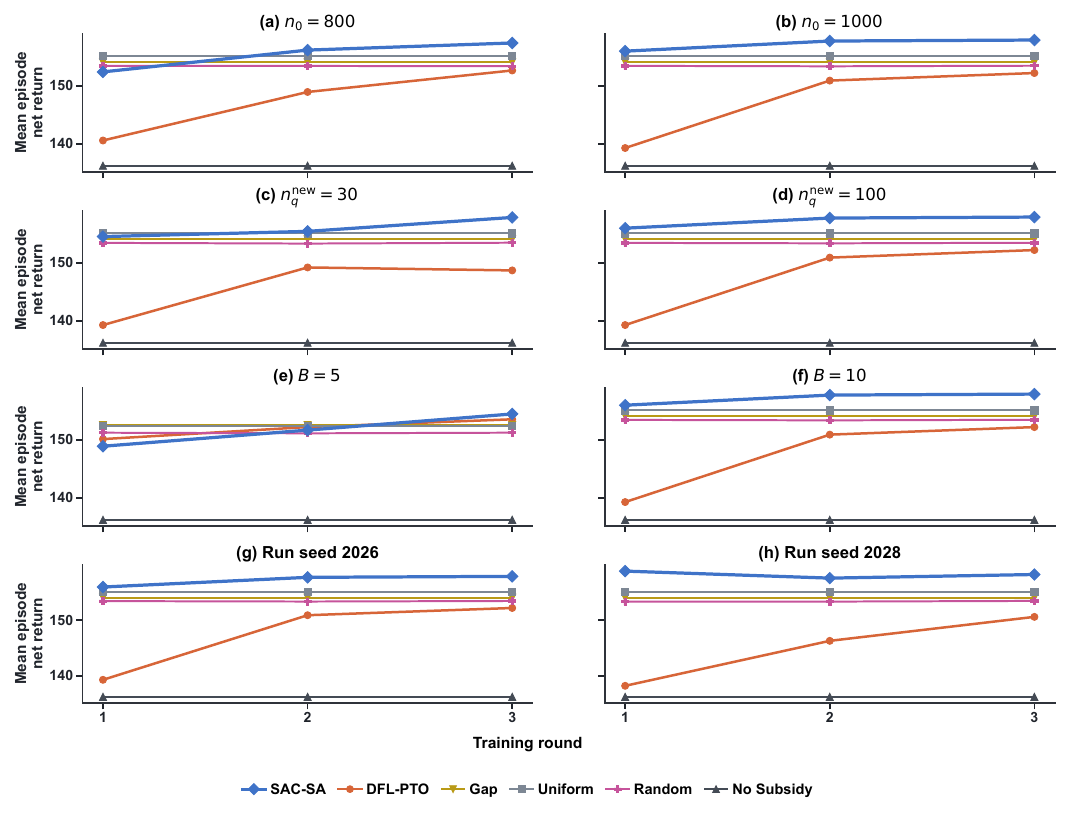}
		\caption{{Mean episode net return by round} for the real-data-calibrated \(T=6\)
			single-factor analysis.}
		\Description{\figurealt}
		\label{fig:aa-t6-sensitivity-trajectories}
	\end{figure*}

	We vary one factor at a time around the \(T=6\) semi-synthetic main setting:
	\(M=2\), \(B=10\), \(n_0=1000\),
	\(n_q^{\mathrm{new}}=100\), and run seed 2026.  We compare
	\(n_0\in\{800,1000\}\),
	\(n_q^{\mathrm{new}}\in\{30,100\}\),
	\(B\in\{5,10\}\), and run seeds 2026 and 2028.  The city count remains fixed
	at two because the source panel contains two cities.  All other settings are
	unchanged.  Figure~\ref{fig:aa-t6-sensitivity-trajectories} reports the mean
	round trajectories, with each row varying one factor.
	
	Among the methods shown, SAC-SA has the highest final-round mean in all eight panels and
	generally improves over rounds.  One seed produces a temporary second-round
	decline, followed by recovery in the final round.  Overall, its final-round
	advantage is stable across the tested initial-log sizes, new-data amounts,
	budgets, and seeds. {The A/A design supplies background variation under a fixed dispatch policy. The benchmark defines zero subsidy as its reference action and imposes the intervention curve above to simulate subsidy responses.}
	
	\subsection{Public-Grid-Calibrated City-Panel DGP}
	\label{app:public-grid-dgp}
	{The public \href{https://github.com/callmespring/MDPOD}{MDPOD implementation}
	reproduces the 20-step grid example in Section~6.1 of \citet{xu2018largescale}.}
	In our adaptation, each city uses a \(9\times9\) grid and one dispatch
	step per interval. We use the same distance-based rule in all three cities:
	among feasible order--driver pairs, shorter Manhattan pickup distances are
	prioritized in greedy one-to-one matching.  The three cities contain
	\((70,90,105)\) initial orders and \((30,27,25)\) drivers, respectively, and
	differ in demand peaks, initial driver locations, and response scales.
	
	Before matching orders to drivers at each step, we aggregate the grid state
	to the city--time level. The aggregate state \(\mathbf V^{\mathrm{grid}}_{mt}\)
	summarizes orders, drivers, matchability, waiting and expiration, driver
	returns, pickup distance, pair availability, and candidate-trip value.
	Fixed city characteristics and demand-peak information are also included in
	the local state. The matches made during that step determine the no-subsidy response
	\[
	Z^0_{mt}
	=\sum_{o:\,\text{matched at }(m,t)}
	s_m^{\mathrm{resp}}(1+d_o^{\mathrm{trip}}),
	\]
	where \(s_m^{\mathrm{resp}}\) is the response scale of city \(m\) and
	\(d_o^{\mathrm{trip}}\) is the travel distance of matched trip \(o\).  Thus
	\(Z^0_{mt}\) is a distance-weighted response measure, not a trip count. {In the Grid reward, one unit of subsidy costs one unit of this response score.}
	
	We generate 10,000 no-subsidy panel days, each with one trajectory per city.
	All cities from a given day go into the same split
	(Table~\ref{tab:grid-main-hyperparameters}).
	A pooled neural baseline estimates
	\begin{equation}
		f^0_\omega(S^{\mathrm{grid}}_{mt},\tau_t)
		=\bigl(\widehat Z^0_{mt},
		\widehat{\mathbf V}^{0,\mathrm{grid}}_{m,t+1}\bigr),
		\label{eq:public-grid-baseline}
	\end{equation}
	where \(S^{\mathrm{grid}}_{mt}\) contains the aggregate and fixed city
	features, \(\tau_t\) is the time information defined in
	Section~\ref{sec:problem-formulation}, and \(\omega\) denotes the fitted
	network parameters.  Complete residual paths are retained.  Each controlled
	DGP episode samples an opening state and the corresponding residual path from
	the same day, preserving their empirical association.  Architecture, data
	splits, and fitting details are given in
	Appendix~\ref{app:impl-grid}.
	
	The subsidy intervention is fixed before policy training.  It uses the
	reference budget \(B_{\mathrm{ref}}=10\) and the bounded city-level intensity
	\begin{equation}
		\begin{aligned}
			I_{mt}
			&=\min\!\left\{0.60,\frac{A_{mt}}{B_{\mathrm{ref}}/M}\right\},\\
			h^{\mathrm{grid}}(I)
			&=0.15\log(1+I/0.15),\\
			\Delta^Z_{mt}
			&=\gamma_{mt}\rho(S^{\mathrm{grid}}_{mt})
			h^{\mathrm{grid}}(I_{mt}),\\
			\Delta^V_{mt}
			&=\mathbf b_Z(S^{\mathrm{grid}}_{mt})\Delta^Z_{mt}
			\\[-2pt]
			&\quad+\mathbf b_I(S^{\mathrm{grid}}_{mt})
			h^{\mathrm{grid}}(I_{mt}).
		\end{aligned}
		\label{eq:public-grid-intensity}
	\end{equation}
	Here \(I_{mt}\) is city \(m\)'s subsidy relative to an equal division of the
	reference budget, capped to avoid extreme extrapolation.  The fixed coefficient
	\(\gamma_{mt}\) captures city and time heterogeneity, while
	\(\rho(S^{\mathrm{grid}}_{mt})\) is a nonnegative multiplier based on current
	demand--supply balance, supply--demand pressure, and feasible-match availability.
	It is zero when no feasible order--driver pair exists.  The fixed vectors
	\(\mathbf b_Z(\cdot)\) and \(\mathbf b_I(\cdot)\) specify how the response
	increase and subsidy intensity change the next city state.  Thus
	\(h^{\mathrm{grid}}\) gives both
	response and state changes diminishing marginal effects, and all intervention
	coefficients are fixed before policy training.
	
	The resulting recursive DGP is
	\begin{equation}
		\begin{aligned}
			Z_{mt}&={\bigl[\,[\widehat Z^0_{mt}+\epsilon^Z_{mt}]_+ +\Delta^Z_{mt}\,\bigr]_+},\\
			\mathbf V^{\mathrm{grid}}_{m,t+1}
			&=\widehat{\mathbf V}^{0,\mathrm{grid}}_{m,t+1}
			+\epsilon^{V}_{m,t+1}+\Delta^{V}_{mt}.
		\end{aligned}
		\label{eq:public-grid-controlled-dgp}
	\end{equation}
	where \(\epsilon^Z\) and \(\epsilon^V\) are the sampled day-level residual
	paths. {Here \([x]_+=\max(x,0)\). The no-subsidy response is floored at zero before adding the
	intervention.} After each update, the implementation enforces basic physical ranges,
	such as nonnegative counts and matchability between zero and one.  This
	prevents recursive neural predictions from leaving meaningful state ranges. 
	
	\subsubsection{Simulator diagnostics}
	\label{app:grid-diagnostics}
\begin{figure*}[t]
		\def\figurealt{Three panels compare overall and worst-interval response
			R-squared and the policy-rollout value gap over three rounds.}
		\centering
		\includegraphics[alt={\figurealt},width=\textwidth]{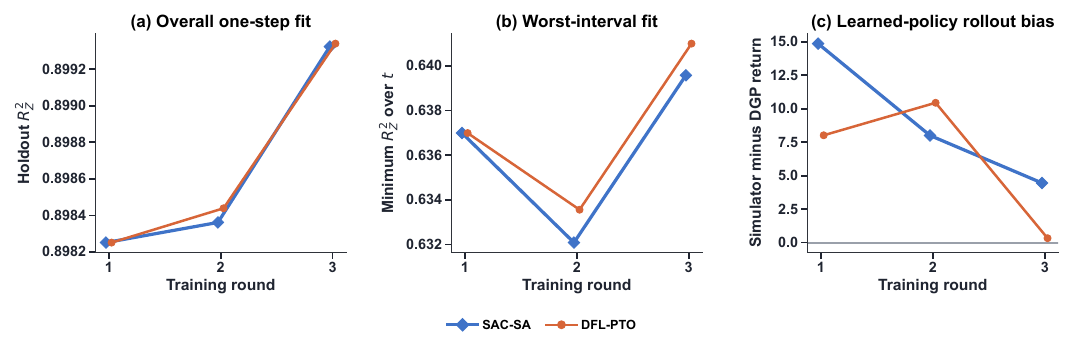}
		\caption{Simulator diagnostics for the public-grid-calibrated setting, using
			the metrics in Equations~\eqref{eq:appendix-holdout-r2}--\eqref{eq:appendix-rollout-gap}.}
		\Description{\figurealt}
		\label{fig:public-city-simulator-diagnostics}
	\end{figure*}

	Figure~\ref{fig:public-city-simulator-diagnostics} reports the same diagnostics
	for the $M=3$, $T=20$ main setting in Section~\ref{sec:main-results}.
	
	The pooled fit is stable, while the lower worst-interval score reveals harder
	parts of the day.  Both simulators are optimistic for their learned policies
	in the first round, but the rollout gaps shrink by the final round.  This is
	consistent with new policy-generated logs improving calibration near the
	actions actually visited; it does not validate unsupported policies.
	
	\subsubsection{Single-factor sensitivity}
	\label{app:grid-sensitivity}
\begin{figure*}[!t]
		\def\figurealt{Ten panels show mean episode net return for six methods over three
			rounds while varying one experimental factor at a time.}
		\centering
		\includegraphics[alt={\figurealt},width=0.94\textwidth]{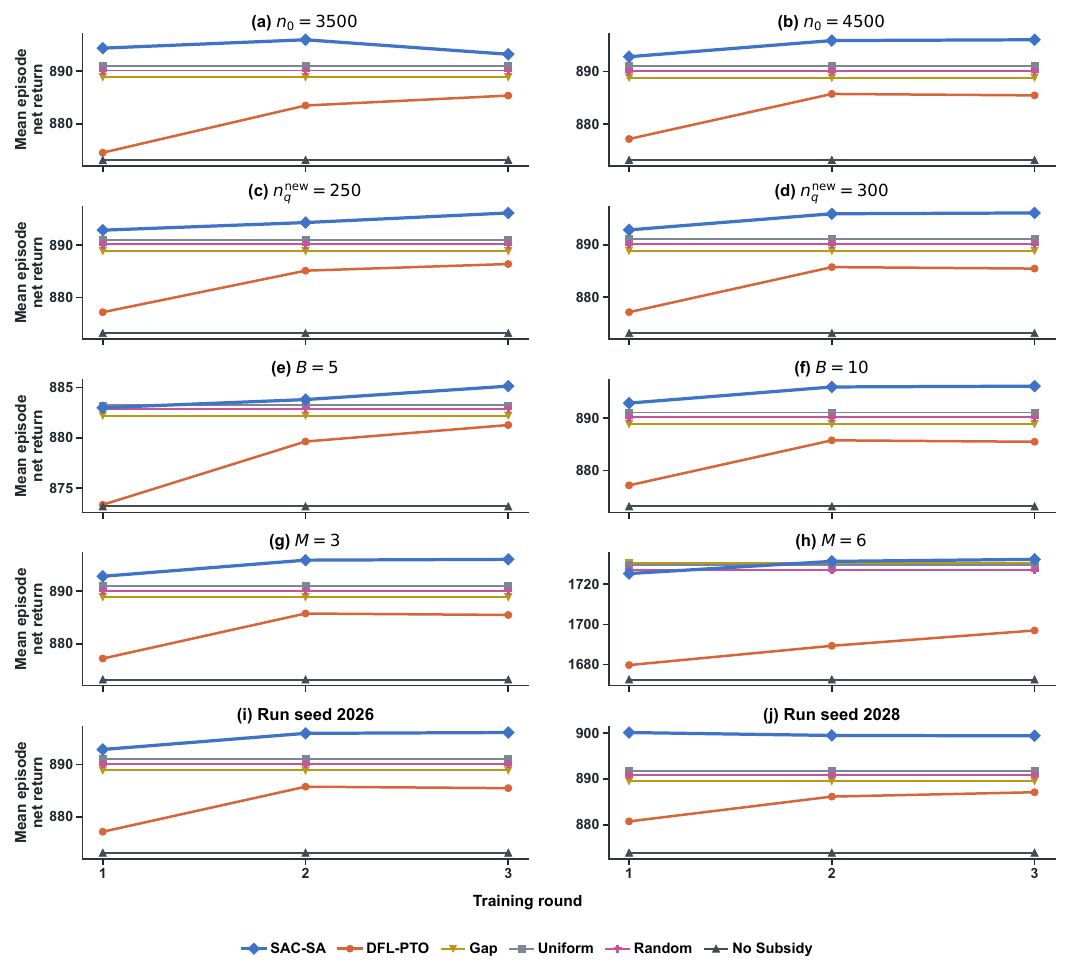}
		\caption{{Mean episode net return by round} for the public-grid-calibrated
			single-factor analysis.}
		\Description{\figurealt}
		\label{fig:public-city-sensitivity-trajectories}
	\end{figure*}

	Finally, we vary one factor around the public-grid main setting in
	Section~\ref{sec:main-results}:
	\(M=3\), \(T=20\), \(B=10\),
	\(n_0=4500\), \(n_q^{\mathrm{new}}=300\), and run seed 2026.  The tested values
	are \(n_0\in\{3500,4500\}\), \(n_q^{\mathrm{new}}\in\{250,300\}\),
	\(B\in\{5,10\}\), \(M\in\{3,6\}\), and run seeds 2026 and 2028.  All other
	simulator and policy settings match the main experiment.  The run-seed sweep
	changes logging, optimization, and evaluation randomness while retaining the
	same structural DGP specification.  Figure~\ref{fig:public-city-sensitivity-trajectories}
	reports the resulting mean trajectories.
	
	Among the methods shown, SAC-SA has the highest final-round mean in every panel. Its
	trajectory improves in most, but not all, configurations; under the smaller
	initial log and the alternative run seed it declines slightly while still
	finishing above every comparator. The grid-derived panel supplies no-subsidy dynamics. The intervention curve and subsequent policy evaluations operate in a controlled city-panel environment.
	
	\section{Implementation Details}
	\label{app:implementation}
	
	This appendix gives the implementation details needed to reproduce the
	experiments: the learned-simulator inputs and outputs, uncertainty penalty,
	actor--critic updates, model sizes, hyperparameters, and training across
	outer rounds.
	
	\subsection{Simulator Inputs and Outputs}
	\label{app:simulator-outputs}
	
	At interval \(t\), the policy first observes \(S_t\) and chooses the city-level
	subsidy action \(A_t\).  The current action is therefore not part of the
	pre-action state.  To predict the response and next state, the learned
	simulator uses both \(S_t\) and \(A_t\), together with an interval encoding.
	The state features describe current city conditions, the remaining budget, and
	time; continuous features are standardized using the training log.  The action
	features describe the amount and allocation pattern of the subsidy just chosen.
	In the fully synthetic and real-data-calibrated settings, they include each
	city subsidy divided by the daily budget, its square, and the total spending
	share.  In the public-grid setting, they include scaled city subsidies, city
	shares, the total spending share, allocation concentration, and the largest
	city share. These features help the simulator distinguish total spending,
	city-level subsidy intensity, and allocation concentration, and capture
	nonlinear changes in the response and state transition.  They are derived from
	\(A_t\) and are not additional decision variables.  One time-conditioned
	network is shared by all intervals. The outputs differ only in the state variables needed by each environment:
	\begin{itemize}
		\item \textbf{Fully synthetic:} current response \(Z_t\) and next demand,
		supply, and context \((X_{t+1},Y_{t+1},C_{t+1})\).
		\item \textbf{Real-data-calibrated:} current response \(Z_t\) and next
		demand, supply, and context \((X_{t+1},Y_{t+1},C_{t+1})\). During rollouts,
		context is recomputed from next-period demand and supply using
		Equation~\eqref{eq:aa-intervention-components}.
		\item \textbf{Public-grid-calibrated:} current response \(Z_t\) and the next
		aggregate city state \(\mathbf V^{\mathrm{grid}}_{t+1}\).
	\end{itemize}
	{The network gives a point prediction for each output.}  A sampled
	day-level residual path is added during a synthetic rollout, as described in
	Appendix~\ref{app:environments}.  The remaining budget is updated as
	\(H_{t+1}=H_t-\mathbf{1}^{\top}A_t\), and the interval advances from \(t\)
	to \(t+1\); neither quantity is predicted by the neural network.
	\subsection{Uncertainty Penalty}
	\label{app:pessimism-scores}
	
	At outer round \(q\), let
	\(\widehat Z_{q,t}^{(\ell)}(S_t,A_t)\in\mathbb R^M\) be the response
	predicted by bootstrap model \(\ell\).  For city \(m\), we compute the
	empirical standard deviation across the bootstrap predictions,
	\[
		\sigma^{\mathrm{boot}}_{q,mt}(S_t,A_t)
		=
		\operatorname{sd}_{\ell}
		\left\{
		\widehat Z_{q,mt}^{(\ell)}(S_t,A_t)
		\right\}.
	\]
	Only disagreement in the response \(Z_t\) enters the penalty; disagreement
	in predicted next-state variables does not.  The round index \(q\) is
	implicit in the notation \(u(S_t,A_t)\) used in
	Equation~\eqref{eq:pessimistic-reward}.
	
	In the fully synthetic and real-data-calibrated settings, city responses can
	have different scales.  Let \(\sigma^{\mathrm{log}}_{mt}>0\) be the standard deviation of the
	logged response for city \(m\) at interval \(t\), computed once from the
	initial training log and bounded away from zero.  We use
	\[
		u(S_t,A_t)
		=
		\sum_{m=1}^{M}
		\frac{\sigma^{\mathrm{boot}}_{q,mt}(S_t,A_t)}
		{\sigma^{\mathrm{log}}_{mt}}.
	\]
	This scaling prevents a city with a numerically larger response from
	dominating the penalty.  In the public-grid setting, all city responses use
	the same calibrated score units, so the ensemble penalty is
	\[
		u(S_t,A_t)
		=
		\left(
		\sum_{m=1}^{M}
		\left\{\sigma^{\mathrm{boot}}_{q,mt}(S_t,A_t)\right\}^{2}
		\right)^{1/2}.
	\]
	A larger value means that the bootstrap models give less consistent response
	predictions for the proposed subsidy action.
	
	In Grid, the simulated replay buffer stores
\[
R_t^{\mathrm{train}}=(R_t^{\mathrm{pess}}-c_t)/s_{\mathrm{grid}}
-\lambda_{\mathrm{sup}}[d_t-d_t^0]_+ .
\]
The initial log fixes the mean reward \(c_t\) for each period and the pooled reward SD
\(s_{\mathrm{grid}}\), floored at one. The distance \(d_t\) is measured from the current
standardized state--action features to the nearest logged prototype for period \(t\).
Only distance above the period's threshold \(d_t^0\) incurs the support penalty.
The observed replay buffer stores \((R_t-c_t)/s_{\mathrm{grid}}\).
{Grid compares a candidate policy with the current checkpoint on paired simulator
	rollouts, using {simulated episode net returns adjusted for simulator uncertainty and support penalties}. It retains the
	candidate when the lower confidence bound on the paired mean gain is nonnegative.}
In every benchmark, target evaluation uses the episode net return \(\sum_{t=1}^T R_t\).
The main Grid setting uses \(\lambda_{\mathrm{sup}}=0.03\).
Ensemble disagreement measures dispersion across response predictions.
Residual paths represent episode-to-episode variation.

\paragraph{Normalized penalty strength.}
For the A/A $T=6$ sensitivity analysis in Table~\ref{tab:ext-kappa}, let $u_1$
denote the standardized response disagreement defined above, evaluated with the
first fitted ensemble. Each city-by-period response SD in its denominator
is floored at $10^{-3}$. For each training seed, the initial log
$\mathcal D_0$ supplies the scales for converting $\kappa$ into a penalty
coefficient. Averaging over all periods gives
\[
\begin{aligned}
s_R&=\operatorname{SD}_{\mathcal D_0,\mathrm{pop}}(R_t),&
s_u&=\sqrt{\mathbb E_{\mathcal D_0}[u_1^2]},\\
\lambda_{\rm pess}&=\kappa\,s_R/\max(s_u,10^{-8}).
\end{aligned}
\]
The scales stay fixed throughout training. Since $s_u$ exceeds its floor in
these runs, $\kappa$ expresses the initial root mean square penalty in units
of the one-step reward SD. The five prespecified values are
$0,0.01,0.03,0.1,0.3$. The original environment-specific coefficients were
informed by returns on the controlled target DGP.

	\subsection{Actor--Critic Updates}
	\label{app:actor-density}

	Given \(S_t\), the actor makes two decisions.  A Beta distribution determines
	the fraction of remaining budget to spend, and a Dirichlet distribution
	divides that amount across cities.  Reparameterized sampling allows both
	decisions to be trained through the critic.  We use two critics and take the
	smaller value estimate in the actor and target updates to reduce value
	overestimation.  {The actor objective regularizes the clipped Dirichlet log density of the city shares. The spending
	gate learns through the critic value.}
	
	\subsection{Model and Training Settings}
	\label{app:scenario-hyperparameters}
	
	In round 1, the simulator is trained on the initial log. In later rounds,
	training starts from the preceding simulator parameters and continues on the
	updated cumulative log for fewer epochs. Bootstrap models fit day-level
	resamples of the cumulative log to measure response uncertainty. In the
	Grid setting each bootstrap fit starts from the current round's simulator.
	
	\subsubsection{Fully synthetic settings}
	\label{app:impl-synthetic}
	Both horizons use base seed 2026, with separate random streams for logging,
	model fitting, online collection, validation, holdout, and final evaluation.
	The simulator is a SiLU network with hidden widths \((512,256,128)\), dropout
	0.02, and linear output heads.  Before computing the loss, the prediction error
	for each output variable is divided by its standard deviation in the training
	log.  This puts variables with different numerical ranges on comparable
	scales.  We then compute mean squared error separately for the response and the
	three next-state blocks.  Their normalized weights are \(6/9\) for \(Z_t\) and
	\(1/9\) for each of \(X_{t+1}\), \(Y_{t+1}\), and \(C_{t+1}\); hence response
	prediction accounts for two-thirds of the total simulator loss.  We use AdamW
	with learning rate
	\(8\times10^{-4}\) and weight decay \(5\times10^{-6}\).  Residual paths
	are estimated from the cumulative log for each interval and sampled during
	simulator rollouts.  Initial states and residual paths are sampled
	independently, following the fully synthetic DGP.
	
	The SAC-SA actor and each twin critic use two hidden layers of width 256.  We
	use Adam with learning rate \(3\times10^{-4}\), target-update
	rate 0.005, Smooth-L1 critic loss with threshold 1, 5,000 simulator episodes
	per round, and two online gradient updates per newly observed transition with
	minibatch size 256.  {The reserve gate targets an initial mean spend share of 0.20 and concentration 30. Clipping the
	shape logits gives effective shapes of about \(6\) and \(20.001\), an initial mean of \(0.23076\) and a
	concentration of \(26.001\).}
	DFL-PTO uses one two-layer \((256,256)\) score network per interval, trained for
	150 epochs with learning rate \(10^{-3}\).  Its loss combines logged-reward
	regression and simulator-teacher decision loss with equal weight and softmax
	temperature 1.  At each state, DFL-PTO selects from no subsidy, four fixed
	allocation rules (uniform, gap, demand, and shortage) at spending fractions
	0.25, 0.50, 0.75, and 1.0, and a set of random feasible allocations.
	Table~\ref{tab:synthetic-main-hyperparameters} summarizes the data sizes and
	remaining training settings for both horizons.
	
	\begin{table}[t]
		\caption{Main hyperparameters for the fully synthetic scenarios.}
		\label{tab:synthetic-main-hyperparameters}
		\centering
		\footnotesize
		\setlength{\tabcolsep}{4pt}
		\begin{tabular}{@{}lcc@{}}
			\toprule
			Setting & \(T=6\) & \(T=12\) \\
			\midrule
			Initial / new logged days & 800 / 100 & 1500 / 150 \\
			Validation / holdout days & 1200 / 1200 & 1200 / 1200 \\
			Simulator epochs (\(q=1/q>1\)) & 700 / 100 & 800 / 100 \\
			Simulator batch size & 4096 & 2048 \\
			Bootstrap models; epochs (\(q=1/q>1\)) & 8; 50 / 25 & 5; 100 / 50 \\
			SAC batch; replay capacity & 2048; \(1.5\!\times\!10^6\) & 1024; \(1.5\!\times\!10^6\) \\
			SAC gradient steps / update & 4 & 4 \\
			DFL random allocations; batch & 128; 2048 & 256; 1024 \\
			\(\lambda_{\mathrm{pess}}\); temperature & 0.005; 0.05 & 0.005; 0.05 \\
			Validation / final episodes & 500 / 2000 & 500 / 2000 \\
			\bottomrule
		\end{tabular}
	\end{table}
	
	\subsubsection{Real-data-calibrated settings}
	\label{app:impl-semi}
	Both horizons use base seed 2026.  The initial logging mixture includes no-,
	low-, medium-, and high-spend rules with several city-allocation patterns.  A
	spend scale of 1.8 broadens its coverage of high-spend actions.  The simulator
	uses the same input features, network, standardized weighted loss, and optimizer
	as in Appendix~\ref{app:impl-synthetic}.  For each synthetic rollout, the
	initial state and complete residual path are sampled from the same logged
	target episode, preserving their within-episode relationship.
	
	SAC-SA uses the same actor--critic architecture, optimizer, and reserve-gate
	initialization as in Appendix~\ref{app:impl-synthetic}.  During online data
	collection, the deployed policy is mixed with exploratory actions; the observed
	transitions are then used for actor--critic refinement and added to the
	cumulative log.  DFL-PTO uses the same score model, loss, fixed spending
	fractions, and candidate-allocation rules as in
	Appendix~\ref{app:impl-synthetic}.  Table~\ref{tab:aa-main-hyperparameters}
	lists the data sizes and horizon-specific training settings.  Validation,
	holdout, and final evaluation use separate random streams derived from the
	common base seed.
	
	\begin{table}[t]
		\caption{Main hyperparameters for the real-data-calibrated scenarios.}
		\label{tab:aa-main-hyperparameters}
		\centering
		\footnotesize
		\setlength{\tabcolsep}{4pt}
		\begin{tabular}{@{}lcc@{}}
			\toprule
			Setting & \(T=6\) & \(T=12\) \\
			\midrule
			Initial / new logged days & 1000 / 100 & 1500 / 200 \\
			Validation / holdout days & 1200 / 1200 & 1200 / 1200 \\
			Simulator epochs (\(q=1/q>1\)) & 800 / 180 & 800 / 120 \\
			Simulator batch size & 2048 & 2048 \\
			Bootstrap models; epochs (\(q=1/q>1\)) & 8; 160 / 50 & 12; 180 / 35 \\
			SAC batch; replay capacity & 1024; \(1.5\!\times\!10^6\) & 1024; \(8\!\times\!10^5\) \\
			SAC gradient steps / update & 4 & 3 \\
			Online updates / transition & 2 & 1 \\
			Online batch; exploration mixture & 256; 0.20 & 256; 0.20 \\
			DFL epochs & 150 & 150 \\
			DFL random allocations; batch & 128; 1024 & 128; 1024 \\
			\(\lambda_{\mathrm{pess}}\); temperature & 0.20; 0.05 & 0.18; 0.03 \\
			Validation / final episodes & 500 / 2000 & 500 / 2000 \\
			\bottomrule
		\end{tabular}
	\end{table}
	
	\subsubsection{Public-grid-calibrated setting}
	\label{app:impl-grid}
	The controlled DGP in Appendix~\ref{app:public-grid-dgp} first fits a frozen
	no-subsidy baseline from microscopic city-day trajectories.  Complete days are
	split before fitting so that baseline training, calibration, diagnostics, and
	final evaluation use disjoint trajectories.  Continuous inputs and outputs are
	standardized using the training pool.  The baseline network maps the aggregate
	city state, fixed city features, and interval to the response and next city
	state, using separate output heads for these two predictions.
	
	The initial policy log balances seven total-spending levels, several spending
	schedules across the 20 intervals, and several city-allocation rules, including
	uniform, gap-based, demand-based, concentrated, and random allocations.  At each
	outer round, the learned
	simulator is fitted to the cumulative policy log and predicts the response and
	next aggregate state.  Its output is the sum of a state-dependent baseline and
	a subsidy-dependent change; the latter is constrained to zero for a city that
	receives no subsidy. We compute full-day residual paths on a separate
	calibration log and sample each path with its own initial state. Bootstrap
	models measure disagreement in the predicted response.
	
	Before policy training, a fixed quality check requires adequate overall and
	worst-interval response fit on logged holdout transitions.  This check can stop
	an inadequate simulator but does not choose among policies.  Rollout comparisons
	between the learned simulator and the target DGP are reported only as
	diagnostics.
	
	SAC-SA uses larger LayerNorm--SiLU actor and critic networks for this
	higher-dimensional state. {The target initial spend share is 0.10. Clipping the shape logits gives an
	initial mean of about 0.11764.} Rewards are centered by interval and rescaled only
	for optimization; all reported returns remain on the original scale.  The
	city-share temperature is learned automatically.  A behavior-support penalty
	discourages actions far from the logged action patterns, and newly observed
	transitions are used for online actor--critic refinement and the next simulator
	update.
	
	DFL-PTO uses one score network per interval and the same fixed spending
	fractions and allocation rules described in
	Appendix~\ref{app:impl-synthetic}.  For both learning methods, a newly trained
	checkpoint is compared with the incumbent on paired learned-simulator rollouts.
	The candidate is retained only when the lower confidence bound on the paired mean gain is nonnegative. Appendix~\ref{app:pessimism-scores} defines the SAC-SA score. {In the run shown in Figure~\ref{fig:public-grid-round-trajectories}, both
	learned methods collected 900 days. DFL-PTO's final fit used the first 600. SAC-SA retained its pre-replay
	checkpoint in all three rounds.} Table~\ref{tab:grid-main-hyperparameters} gives the
	numerical settings.
	
	\begin{table}[t]
		\caption{Main hyperparameters for the public-grid-calibrated scenario.}
		\label{tab:grid-main-hyperparameters}
		\centering
		\footnotesize
		\setlength{\tabcolsep}{3pt}
		\renewcommand{\arraystretch}{0.92}
		\begin{tabular}{@{}p{0.61\columnwidth}p{0.31\columnwidth}@{}}
			\toprule
			Setting & Value \\
			\midrule
			\(M\); \(T\); \(B\); outer rounds & 3; 20; 10; 3 \\
			Microscopic calibration days & 10,000 \\
			Baseline split (train/cal./val./hold./res./eval.) &
			50/8/8/8/8/18\% \\
			Baseline hidden widths & \(256,256,128\) \\
			Baseline epochs; batch size & 100; 8192 \\
			Baseline learning rate; patience & \(10^{-3}\); 15 \\
			\addlinespace
			Initial / new logged days & 4500 / 300 \\
			Residual-calibration / validation / holdout days & 1200 / 800 / 800 \\
			Simulator hidden widths; head width & \(768,512,256\); 256 \\
			Simulator epochs (\(q=1/q>1\)) & 600 / 120 \\
			Simulator batch; learning rate & 4096; \(3\times10^{-4}\) \\
			Bootstrap models; epochs & 12; 120 \\
			Holdout \(R_Z^2\) thresholds (overall / worst interval) & 0.80 / 0.45 \\
			\addlinespace
			Actor / critic hidden widths & \(512,512,256\) \\
			Simulator training episodes (\(q=1/q>1\)) & 7000 / 3000 \\
			Rollout batch; replay updates / batch & 256; 128 \\
			SAC batch; replay capacity & 1024; 750,000 \\
			SAC learning rate; target-update rate & \(3\times10^{-4}\); 0.005 \\
			{Target initial spend share}; \(\lambda_{\mathrm{pess}}\) & 0.10; 0.015 \\
			Automatic temperature (initial; range) & 0.08; [0.001, 0.30] \\
			Support penalty; prototypes / interval & 0.03; 512 \\
			Online updates / transition; critic warm-up & 0.04; 200 \\
			Online exploration mixture & 0.25 \\
			\addlinespace
			DFL hidden widths & \(256,256\) \\
			DFL epochs; random allocations; batch & 150; 128; 1024 \\
			DFL decision weight; temperature & 1; 1 \\
			Checkpoint-selection episodes; critical value & 1200; 1.645 \\
			Final-evaluation episodes & 2000 \\
			\bottomrule
		\end{tabular}
	\end{table}

\subsubsection{Extended baseline objectives, execution and provenance}
\label{app:baseline-protocol}
CQL-FT adds a conservative term to critic regression. At states with positive
budget it estimates a log integral of exponentiated Q over feasible monetary
actions by importance sampling from the policy and the uniform law on the
budget polytope, then subtracts the Q value at the logged action.
MOPO-FT branches short rollouts from logged states. A held-out likelihood
selects the elite Gaussian dynamics models. A sampled elite generates the next
transition, while the largest elite predictive-SD norm in standardized output
coordinates supplies the penalty after conversion to reward units.
Both methods use the feasible Beta--Dirichlet map and fine-tune on target episodes under the same per-round limit as SAC-SA. For SAC-Lag+Filter let $w$ contain
coordinatewise sigmoid-transformed Gaussian proposals. At positive budget
its multiplier penalizes $[\mathbf1^\top w-1]_+$, increasing with excess
proposed spend. The critic and environment use the filtered monetary action
$H_t\,\mathrm{Proj}_{\mathcal A_1}(w)$, where $\mathcal A_1$ is the unit
budget set. The filter enforces execution feasibility. TD3-$\Pi$net applies
Douglas--Rachford splitting for the forward budget projection and implicit
differentiation for its backward pass. Our implementation checks the numerical
residuals, clips small negative shares to zero and rescales the shares if their
sum exceeds one.
The ordinary TD3-Projection comparator uses its own projection implementation.

The four additional methods are selected by their names in the public launcher.
Main evaluation uses conditional
mean actions for SAC-SA, CQL-FT and MOPO-FT, noise-free actions for TD3, and
the filtered transformed latent-mean proposal for SAC-Lag. Environmental
randomness remains active. Recorded run configurations document optimizer,
data access and checkpoint settings separately for each scenario.

	\subsection{Training Across Outer Rounds}
	\label{app:sac-updates}
	
	The implementation follows Algorithms~\ref{alg:kdd-inner}--\ref{alg:kdd-outer}.
	It uses twin critics and target networks.  Feasible actions come from the
	Beta--Dirichlet actor.  Simulator-generated and observed transitions remain in
	separate replay buffers.  Each critic fits the target \(y_t\) in
	Section~\ref{sec:pessimistic} using
	\begin{equation}
		\mathcal L_{\mathrm{critic},j}
		=\E\!\left[
		\operatorname{SmoothL1}\!\left(Q_{\psi_j}(S_t,A_t)-y_t\right)
		\right],\qquad j\in\{1,2\},
		\label{eq:sac-critic-loss-kdd}
	\end{equation}
	with Smooth-L1 threshold 1.  Target critics are updated by Polyak averaging.
	
	\paragraph{Ideal action log density and gradient path.}
	Fix a state \(S_t\) with \(H_t>0\).  {Under the ideal policy before numerical clipping, an interior action \(a\) determines its spending
	fraction and city shares by}
	\[
	\bar g(a,H_t)=\frac{\mathbf 1^\top a}{H_t},
	\qquad
	p(a)=\frac{a}{\mathbf 1^\top a}.
	\]
	Because \(G_t\) and \(P_t\) are conditionally independent given \(S_t\), the
	Beta--Dirichlet actor has the following log density with respect to \(M\)-dimensional volume in
	the interior of \(\mathcal A(S_t)\):
	\begin{align}
		\log \pi_\varphi(a\mid S_t)
		={}&
		\log f_{\mathrm{Beta}}\!\left(
		\bar g(a,H_t);\kappa_{1t},\kappa_{2t}\right)
		+
		\log f_{\mathrm{Dir}}\!\left(
		p(a);\mathvec{\eta}_t\right) \notag\\
		&-M\log H_t-(M-1)\log \bar g(a,H_t).
		\label{eq:beta-dirichlet-action-density}
	\end{align}
	Changing from the spending fraction \(g\) to total spending \(c=H_tg\)
	contributes \(H_t\) to the Jacobian. Scaling the \(M-1\) free city shares by
	\(c\) contributes \(c^{M-1}\), giving an absolute determinant of
	\(H_t c^{M-1}=H_t^M g^{M-1}\).  Equation~\eqref{eq:beta-dirichlet-action-density} {applies before numerical clipping. The implementation bounds the shape parameters,
	clips the sampled gate, and floors and renormalizes city shares. These operations can change the distribution
	near the boundary while preserving feasibility.}
	As stated in Section~\ref{sec:pessimistic}, the SAC-SA objective uses only
	the clipped Dirichlet city-share log density
	\(\ell_t^{\mathrm{city}}\).
	
	During an actor update, the Beta and Dirichlet samples use implicit
	reparameterization.  With the critic networks held fixed, the differentiable
	path is
	\[
	\begin{aligned}
		\varphi
		&\longrightarrow
		(\kappa_{1t},\kappa_{2t},\mathvec{\eta}_t)
		\longrightarrow (G_t,P_t)
		\longrightarrow A_t=H_tG_tP_t,\\
		A_t
		&\longrightarrow
		\min_{j=1,2}Q_{\psi_j}(S_t,A_t).
	\end{aligned}
	\]
	For the current state, \(H_t\) is fixed, so a change in the actor parameters
	changes the action through
	\[
	\mathrm d A_t
	=
	H_t\!\left(P_t\,\mathrm dG_t+G_t\,\mathrm dP_t\right).
	\]
	Hence the critic's action gradient updates both the spending gate and the
	city-share distribution.  The gate head has no direct entropy bonus, but it
	still receives the value gradient through \(G_t\mapsto A_t\mapsto Q\).  The
	city-share head receives both this value gradient and the
	\(\ell_t^{\mathrm{city}}\) entropy gradient.
	
	At \(q>1\), actor, critic, target-network, and optimizer states continue from
	the preceding round; the policy is not trained from scratch.  Synthetic replay
	is refreshed for the current simulator and is never treated as observed data.
	The comparison method DFL-PTO is refitted after the cumulative log is
	refreshed, but it has no actor--critic replay stage.
	
	\section{Additional Experimental Results}
	\label{app:additional-results}
	
	This appendix provides detailed results for the method-component ablations
	and {comparisons across training runs}. We also report how returns vary with the feedback budget, penalty strength, ensemble size and number of cities, and after a shift in transition dynamics.
	
	\subsection{Method Component Ablations}
	\label{app:component-ablations}
	
	We vary \(\lambda_{\mathrm{pess}}\) under the fully synthetic \(T=6\)
	protocol while fixing the DGP, initial log, training budget, seed, and all
	unrelated settings.  No pessimism sets
	\(\lambda_{\mathrm{pess}}=0\).  For each nonzero penalty, we independently
	retrain both Full SAC-SA and a matched No-real-replay variant.  The latter
	still adds newly collected transitions to the next simulator fit but does not
	use them for actor--critic updates.
	
		Table~\ref{tab:synthetic-t6-component-gaps} reports paired differences
		using the same evaluation episodes. Pessimism is not uniformly beneficial during
	early training: at \(0.005\), \(0.02\), and \(0.10\), No pessimism is better in
	at least one of the first two rounds.  However, every nonzero penalty has a
	positive final-round gap, and \(0.05\) is positive in all three rounds.  The
	evidence therefore supports a final-round benefit from a suitably calibrated
	penalty, not the claim that pessimism always improves every update.
	
	Full SAC-SA has a higher mean than its matched No-real-replay run in every
	reported cell.  The large early gaps and smaller positive final gaps indicate
	that actor--critic replay on newly observed transitions mainly speeds up
	adaptation and retains a more modest final benefit.  At
	\(\lambda_{\mathrm{pess}}=0.05,q=2\), the paired interval includes zero, so that
	single comparison is inconclusive.  {Both variants use their new transitions in the next simulator fit. The return difference includes
	any effect of replay on later data collection.}
	In Synthetic \(T=6\) at \(\lambda_{\mathrm{pess}}=0.005\), the final-round mean
{episode net return} of full SAC-SA exceeds that of the no-pessimism variant by \(0.054\)
(95\% paired Monte Carlo interval \([0.008,0.100]\)) and that of the
no-real-replay variant by \(0.421\) (\([0.370,0.471]\)).
{We compute both intervals from paired {episode net returns} on the same 2,000 evaluation
	episodes, keeping the trained policies fixed.} The other intervals in Table~\ref{tab:synthetic-t6-component-gaps} use the same paired evaluation protocol.

	\begin{table*}[!t]
		\caption{Paired component-ablation gaps in synthetic \(T=6\).  Each entry is
			Full SAC-SA minus the comparator, with a 95\% Monte Carlo interval from
			the same 2,000 evaluation episodes.}
		\label{tab:synthetic-t6-component-gaps}
		\centering
		\scriptsize
		\setlength{\tabcolsep}{5pt}
		\begin{tabular}{clccc}
			\toprule
			\(\lambda_{\mathrm{pess}}\) & Comparator
			& \(q=1\) & \(q=2\) & \(q=3\) \\
			\midrule
			0.005 & No pessimism
			& $-0.491\;[-0.534,-0.447]$
			& $-0.816\;[-0.884,-0.749]$
			& $0.054\;[0.008,0.100]$ \\
			& No real replay
			& $12.327\;[12.256,12.399]$
			& $6.562\;[6.466,6.658]$
			& $0.421\;[0.370,0.471]$ \\
			0.02 & No pessimism
			& $-0.298\;[-0.333,-0.263]$
			& $0.064\;[0.010,0.118]$
			& $0.285\;[0.241,0.329]$ \\
			& No real replay
			& $12.442\;[12.376,12.507]$
			& $4.231\;[4.162,4.301]$
			& $0.786\;[0.727,0.844]$ \\
			0.05 & No pessimism
			& $0.358\;[0.323,0.392]$
			& $0.238\;[0.190,0.286]$
			& $0.081\;[0.041,0.122]$ \\
			& No real replay
			& $5.459\;[5.387,5.530]$
			& $0.038\;[-0.004,0.080]$
			& $0.463\;[0.412,0.515]$ \\
			0.10 & No pessimism
			& $-0.082\;[-0.115,-0.048]$
			& $-0.372\;[-0.427,-0.318]$
			& $0.128\;[0.085,0.170]$ \\
			& No real replay
			& $12.533\;[12.459,12.606]$
			& $7.034\;[6.959,7.109]$
			& $0.843\;[0.787,0.899]$ \\
			\bottomrule
		\end{tabular}
	\end{table*}
	
	\paragraph{Free versus tied spending gate.}
{In a separate Synthetic \(T=6\) experiment, the full actor achieves a higher
	{mean episode net return} than the tied actor in all five seed pairs at the prespecified third round.
	The mean paired gain is \(1.407\) (95\% \(t\) interval \([0.894,1.920]\)).
	The tied actor imposes \(\kappa_{1t}=\sum_m\eta_{mt}\) as in
	Proposition~\ref{prop:dirichlet-nesting-kdd}. The full and tied actors have 75,272
	and 75,279 parameters, respectively. They share the initial action distribution,
	gate-shape cap, data budget and number of updates. The full actor has a lower
	first-round mean.}
Both actors start with \(G\sim\mathrm{Beta}(6,20.001)\) and
\(P\sim\mathrm{Dirichlet}(1,\ldots,1)\). Their third-round episode net returns
are \(70.320\pm0.096\) for the full actor and \(68.913\pm0.469\) for the tied
actor (mean \(\pm\) sample SD across five training runs).

	\subsection[Performance Across Training Runs]{{Performance Across Training Runs}}
	\label{app:training-seeds}
	
	We repeat the fully synthetic $T=6$ and real-data-calibrated $T=6$
	experiments {in five training runs per setting}.  Within each setting, the DGP, initial
	log, data-collection random streams, and paired evaluation noises are fixed.
	The training seed changes network initialization, minibatch order, bootstrap
	resampling, and policy optimization.  Policies trained with different seeds
	{may take different actions from the first round onward under the same external random draws.}
	
{These comparisons use the corresponding $T=6$ DGP and 2,000 paired evaluation episodes per round.} The fully synthetic setting has $M=6$, $B=10$,
	$n_0=800$, and $n_q^{\mathrm{new}}=100$.  {The corresponding A/A setting has \(M=2\), \(B=10\),
	\(n_0=1{,}000\), and \(n_q^{\mathrm{new}}=100\).} 
	
	\begin{figure*}[!t]
		\def\figurealt{Two panels show mean episode net return over three rounds for four learned methods and the best
			operational rule on the Synthetic and A/A benchmarks. Line style identifies
			the training seed. Each point averages 2,000 evaluation episodes.}
		\centering
		\includegraphics[alt={\figurealt},width=0.86\textwidth,trim=0 8bp 0 5bp,clip]{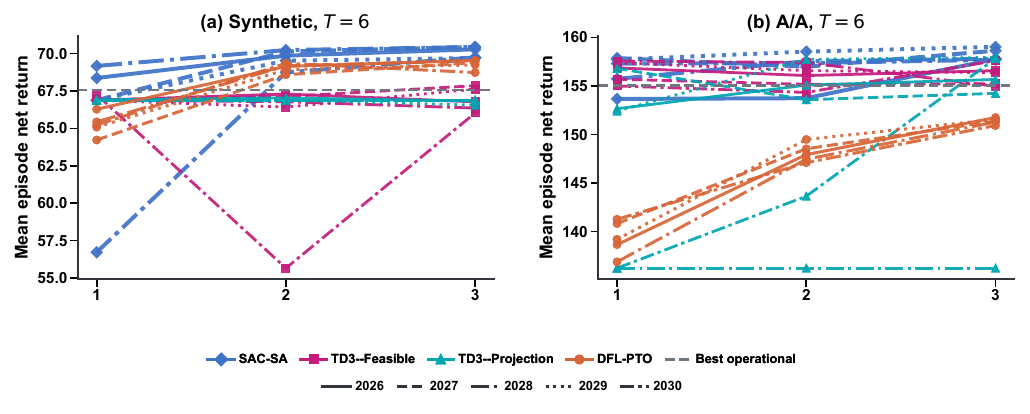}
		\caption[Fixed-DGP trajectories across five training runs]{{Fixed-DGP trajectories on (a) Synthetic and (b) A/A at $T=6$.
				Line styles identify the five training seeds. Each point is the mean episode net return over 2,000 evaluation episodes.}}
		\Description{\figurealt}
		\label{fig:fixed-dgp-training-seeds}
	\end{figure*}

	\subsubsection[Returns by Training Run]{{Returns by Training Run}}
	
	Table~\ref{tab:td3-seed-level} {reports all three rounds for each training run.}  Each entry is the mean over 2,000 evaluation episodes, ordered as
	$q=1/2/3$.  Bold values mark the best method in each round.  The strongest
	operational rule has the same value across rounds because it is not trained.
	
	\begin{table*}[!t]
		\centering
		\caption[Mean episode net returns by training run]{{Mean episode net returns for rounds 1, 2 and 3 of each training run (2,000 evaluation episodes per mean).}}
		\label{tab:td3-seed-level}
		\scriptsize
		\setlength{\tabcolsep}{2.5pt}
		\begin{tabular}{llccccc}
			\toprule
			Scenario & Seed & SAC-SA & TD3--Feasible & TD3--Projection
			& DFL-PTO & Best op. \\
			\midrule
			\multirow{5}{*}{Synthetic ($T=6$)}
			& 2026 & $\mathbf{68.37}/\mathbf{69.86}/\mathbf{70.28}$ & $66.88/67.30/66.77$
			& $66.91/67.03/66.82$ & $66.28/69.14/69.55$ & $67.57/67.57/67.57$ \\
			& 2027 & $66.88/\mathbf{70.14}/\mathbf{70.45}$ & $66.91/67.13/67.85$
			& $66.88/66.88/66.88$ & $64.22/68.58/69.40$ & $\mathbf{67.57}/67.57/67.57$ \\
			& 2028 & $\mathbf{69.17}/\mathbf{70.24}/\mathbf{70.44}$ & $66.90/66.78/66.36$
			& $66.88/66.88/66.88$ & $65.43/69.19/69.53$ & $67.57/67.57/67.57$ \\
			& 2029 & $66.88/\mathbf{69.53}/\mathbf{69.70}$ & $66.89/66.42/67.63$
			& $66.88/66.88/66.56$ & $65.08/68.92/69.25$ & $\mathbf{67.57}/67.57/67.57$ \\
			& 2030 & $56.72/68.74/\mathbf{69.75}$ & $67.26/55.66/66.03$
			& $66.88/66.88/66.88$ & $65.22/\mathbf{69.35}/68.73$ & $\mathbf{67.57}/67.57/67.57$ \\
			\midrule
			\multirow{5}{*}{A/A ($T=6$)}
			& 2026 & $153.66/153.74/\mathbf{157.76}$ & $\mathbf{156.86}/\mathbf{156.07}/156.58$
			& $152.65/155.09/155.67$ & $138.65/147.93/151.75$ & $155.05/155.05/155.05$ \\
			& 2027 & $\mathbf{157.87}/\mathbf{156.97}/\mathbf{158.64}$ & $155.70/155.17/155.22$
			& $156.81/153.58/154.24$ & $140.83/148.53/151.38$ & $155.05/155.05/155.05$ \\
			& 2028 & $155.73/\mathbf{157.54}/\mathbf{157.80}$ & $\mathbf{157.57}/157.41/154.97$
			& $136.23/136.23/136.23$ & $136.88/147.45/151.28$ & $155.05/155.05/155.05$ \\
			& 2029 & $\mathbf{157.71}/\mathbf{158.54}/\mathbf{159.02}$ & $157.39/156.58/156.37$
			& $152.41/157.74/157.93$ & $139.20/149.49/151.55$ & $155.05/155.05/155.05$ \\
			& 2030 & $\mathbf{157.29}/\mathbf{157.36}/157.69$ & $155.00/154.33/157.60$
			& $136.23/143.64/\mathbf{157.81}$ & $141.26/147.10/150.92$ & $155.05/155.05/155.05$ \\
			\bottomrule
		\end{tabular}
	\end{table*}

\subsection{Return under limited target feedback}
\label{app:feedback-cost}
Table~\ref{tab:ext-feedback} compares methods after \(N\) additional training days in
A/A \(T=12\). SAC-SA and model-free SAC with \(\mathcal D_0\) start with the same
1,500 logged days. Online SAC starts without this log. Each additional training day
counts once, including warm-up. Evaluation and diagnostic days are counted separately.
{SAC-SA has the highest {mean episode net return} at all four feedback budgets. Its mean
	advantage over SAC with \(\mathcal D_0\) is largest before any new target training.}
{At \(N=600\), SAC-SA outperforms SAC with \(\mathcal D_0\) in four of five
	seed pairs.} The paired 95\% \(t\) interval for the difference includes zero.
Before collecting new training data, the two methods initialized from \(\mathcal D_0\)
have mean episode net returns of \(162.07\) for SAC-SA and \(153.56\) for model-free SAC.
SAC-SA's mean falls at \(N=200\), peaks at \(N=400\), and falls slightly at \(N=600\).
At \(N=600\), the difference in means is \(1.42\).

\begin{table}[tbp]
\centering
\caption[Episode net return under matched target feedback]{Episode net return in A/A $T=12$ after $N$ new target training episodes {(mean \(\pm\) sample SD across five training runs).}}\label{tab:ext-feedback}
\footnotesize
\setlength{\tabcolsep}{2.5pt}
\begin{tabularx}{\linewidth}{@{}>{\raggedright\arraybackslash}X>{\centering\arraybackslash}X>{\centering\arraybackslash}X>{\centering\arraybackslash}X@{}}
\toprule
\textbf{N} & \textbf{SAC-SA} & \shortstack{\textbf{SAC with}\\$\mathcal D_0$} & \shortstack{\textbf{Online}\\\textbf{SAC}} \\
\midrule
0 & \(162.07\pm1.83\) & \(153.56\pm5.17\) & \(153.06\pm0.00\) \\
200 & \(161.03\pm2.18\) & \(158.94\pm4.86\) & \(156.44\pm1.68\) \\
400 & \(165.01\pm0.96\) & \(161.78\pm3.37\) & \(155.13\pm1.76\) \\
600 & \(164.52\pm0.72\) & \(163.10\pm0.84\) & \(156.84\pm1.19\) \\
\bottomrule
\end{tabularx}
\par
\end{table}

\subsection{Penalty strength and ensemble size}
\label{app:mechanism-results}
On A/A $T=6$, Table~\ref{tab:ext-kappa} varies the normalized penalty strength
defined in Appendix~\ref{app:pessimism-scores}. Among the five values tested,
$\kappa=0.3$ gives the highest mean return after the first round and
$\kappa=0.1$ after the final round.
\par
\begin{table}[b]
\centering
\caption{Episode net return by round $q$ in A/A $T=6$ at five values of the normalized training penalty strength $\kappa$. {Entries give the mean \(\pm\) sample SD across three training seeds.}}\label{tab:ext-kappa}
\footnotesize
\setlength{\tabcolsep}{2.5pt}
\begin{tabularx}{\linewidth}{@{}l>{\centering\arraybackslash}X>{\centering\arraybackslash}X>{\centering\arraybackslash}X@{}}
\toprule
\textbf{\ensuremath{\kappa}} & \textbf{$q=1$ return} & \textbf{$q=2$ return} & \textbf{$q=3$ return} \\
\midrule
0 & \(156.14\pm2.49\) & \(156.22\pm2.94\) & \(156.35\pm2.70\) \\
0.01 & \(156.28\pm2.37\) & \(156.22\pm2.96\) & \(157.67\pm0.92\) \\
0.03 & \(157.28\pm0.33\) & \(155.36\pm2.32\) & \(157.39\pm0.31\) \\
0.1 & \(154.41\pm1.80\) & \(156.81\pm1.09\) & \(158.16\pm0.64\) \\
0.3 & \(157.75\pm0.33\) & \(156.66\pm0.59\) & \(157.61\pm0.89\) \\
\bottomrule
\end{tabularx}
\par
\end{table}
Table~\ref{tab:ext-ensemble} varies the number of bootstrap models while
keeping paired full-day residual sampling fixed. Eight models give the highest
final mean among the three sizes tested, averaged over three training seeds.
\par
\begin{table}[b]
\centering
\caption{Final-round episode net return for ensembles of $K$ bootstrap models in A/A $T=6$ (mean $\pm$ sample SD across three training runs).}\label{tab:ext-ensemble}
\footnotesize
\setlength{\tabcolsep}{2.5pt}
\begin{tabularx}{\linewidth}{@{}>{\raggedright\arraybackslash}X>{\centering\arraybackslash}X@{}}
\toprule
\textbf{K} & \textbf{Episode net return} \\
\midrule
4 & \(156.42\pm2.56\) \\
8 & \(158.15\pm0.14\) \\
12 & \(156.67\pm2.84\) \\
\bottomrule
\end{tabularx}
\par
\end{table}

\subsection{Scaling the number of cities}
\label{app:coverage-results}
In separate six-period synthetic panels, we compare final-round {episode net returns} at each
city count. Relative to TD3-Feasible, SAC-SA's mean is \(4.16\%\) higher at
6 cities, \(0.20\%\) lower at 12, \(2.29\%\) higher at 24, and \(1.62\%\)
higher at 48. Each mean uses two or three training runs. With network widths
and ensemble size fixed, SAC-SA's mean peak GPU tensor memory on the PPU-ZW810
rises from \(0.438\) GiB at 6 cities to \(2.612\) GiB at 48.
Table~\ref{tab:ext-cities} also reports parameter counts and memory use.
Both methods have two training runs at 6 cities and three at 12 and 48 cities.
At 24 cities, SAC-SA has two runs and TD3-Feasible has three.
CPU memory is measured as peak process resident memory.
Parameter counts include target networks and count shared models once.

\begin{table}[tbp]
\centering
\caption{Final-round episode net returns and SAC-SA parameter counts and memory use by number of cities. Gain is the percentage difference in mean episode net return relative to TD3-Feasible at the same city count.}\label{tab:ext-cities}
\footnotesize
\setlength{\tabcolsep}{4pt}

\textbf{(a) Final episode net return (mean $\pm$ sample SD)}\par\smallskip
\begin{tabular*}{\linewidth}{@{\extracolsep{\fill}}lccc@{}}
\toprule
\textbf{Cities} & \textbf{SAC-SA} & \textbf{TD3-Feasible} & \textbf{Gain (\%)} \\
\midrule
6  & \(70.173\pm0.412\)  & \(67.371\pm0.330\)  & 4.16 \\
12 & \(128.987\pm5.957\) & \(129.246\pm2.896\) & -0.20 \\
24 & \(265.049\pm1.512\) & \(259.127\pm0.462\) & 2.29 \\
48 & \(532.340\pm0.818\) & \(523.854\pm1.219\) & 1.62 \\
\bottomrule
\end{tabular*}

\par\medskip
\textbf{(b) SAC-SA parameters and memory}\par\smallskip
\begin{tabular*}{\linewidth}{@{\extracolsep{\fill}}lccc@{}}
\toprule
\textbf{Cities} & \shortstack{\textbf{Parameters}\\\textbf{(millions)}} & \shortstack{\textbf{GPU peak}\\\textbf{(GiB)}} & \shortstack{\textbf{CPU RSS}\\\textbf{peak (GiB)}} \\
\midrule
6  & 2.075 & 0.438 & 3.240 \\
12 & 2.307 & 0.750 & 3.261 \\
24 & 2.771 & 1.369 & 3.296 \\
48 & 3.700 & 2.612 & 3.341 \\
\bottomrule
\end{tabular*}
\end{table}

\subsection{Adaptation after a hidden transition shift}
\label{app:hidden-shift}
In Synthetic \(T=6\), we change the transition dynamics without revealing the
change or its coefficients to the learner. Each policy collects its own target
trajectories under the new dynamics. Both variants use these observations to refit
the simulator. Full SAC-SA also replays them when updating the actor and critics.
{Table~\ref{tab:ext-adapt} reports gains over the no-subsidy policy under the
	same changed dynamics. Full SAC-SA has higher mean gains after both 100 and 200
	new training episodes, with the largest difference at 100 episodes.}
The two variants start with the same mean gain. All three paired differences
favor full SAC-SA at each of the two subsequent checkpoints.

\begin{table}[tbp]
\centering
\caption{Gain in episode net return over the no-subsidy policy under the changed transition dynamics. {Entries give means and sample SDs over three paired training
seeds.}}\label{tab:ext-adapt}
\footnotesize
\setlength{\tabcolsep}{2.5pt}
\begin{tabularx}{\linewidth}{@{}>{\raggedright\arraybackslash}X>{\centering\arraybackslash}X>{\centering\arraybackslash}X@{}}
\toprule
\textbf{New episodes} & \textbf{Full SAC-SA} & \shortstack{\textbf{No actor--critic}\\\textbf{updates on}\\\textbf{observed data}} \\
\midrule
0 & \(0.574\pm1.854\) & \(0.574\pm1.854\) \\
100 & \(3.104\pm0.097\) & \(1.618\pm0.657\) \\
200 & \(3.214\pm0.146\) & \(2.945\pm0.172\) \\
\bottomrule
\end{tabularx}
\par
\end{table}
\predisplaypenalty=5000
	\section{Theoretical Results and Proofs}
	\label{app:proofs}
	
	This appendix proves three structural properties of the actor designs:
	pathwise budget feasibility, nesting of the direct Dirichlet actor within the
	Beta--Dirichlet family, and boundary mass induced by Gaussian projection.
	These results explain the actor parameterization; they do not establish
	convergence or reward optimality for neural SAC-SA.

Appendix~\ref{app:one-step} bounds expected net reward when one allocation remains and gives conditions for improving on a reference allocation at the same state.
	
	\subsection{Exact Feasibility and Factor-Map Coverage}
	\label{app:proof-feasibility}
	
	\begin{proof}[Proof of Proposition~\ref{prop:feasible-coverage-kdd}]
		Fix \(H_t>0\).  We first show that the factorization always produces a
		feasible action.  For any \(g\in[0,1]\) and \(p\in\Delta_M\),
		\(H_tgp\) is componentwise nonnegative and
		\[
			\mathbf 1^\top(H_tgp)
			=H_tg\,\mathbf 1^\top p
			=H_tg
			\le H_t.
		\]
		Hence \(H_tgp\in\mathcal A(S_t)\).
		
		We next show that every feasible action has this form.  Take any
		\(a\in\mathcal A(S_t)\) and let \(c=\mathbf 1^\top a\).  If \(c>0\), set
		\(g=c/H_t\) and \(p=a/c\).  Feasibility gives \(0<g\le1\), while
		\(a\ge0\) and \(\mathbf 1^\top p=1\) give \(p\in\Delta_M\).  These choices
		satisfy \(a=H_tgp\).  If \(c=0\), nonnegativity implies \(a=0\); choosing
		\(g=0\) and any \(p\in\Delta_M\) again gives \(a=H_tgp\).  Thus the
		deterministic factor map covers the entire closed feasible set.
		
		For completeness, the relative interior used to describe the stochastic
		actor is
		\[
			\operatorname{relint}(\Delta_M)
			=\{p\in\Delta_M:p_m>0\text{ for all }m\}.
		\]
		It is called ``relative'' because \(\Delta_M\) lies in the affine
		hyperplane \(\mathbf 1^\top p=1\).  {For the ideal policy with finite positive Beta and}
		Dirichlet parameters, \(G_t\in(0,1)\) and
		\(P_t\in\operatorname{relint}(\Delta_M)\) almost surely.  The stochastic
		actor therefore draws an interior action almost surely. Both factor
		densities are positive throughout their interiors, so every neighborhood
		of a feasible action has positive probability. The support is the closed
		feasible set.
		
		Finally, the remaining-budget update is
		\(H_{t+1}=H_t-\mathbf 1^\top A_t\).  Feasibility keeps \(H_{t+1}\ge0\);
		when \(H_t=0\), the only feasible action is \(A_t=0\).  Summing the update
		from \(t=1\) to \(T\) and using \(H_1=B\) yields
		\[
			H_{T+1}
			=B-\sum_{t=1}^T\mathbf 1^\top A_t,
			\qquad
			\sum_{t=1}^T\mathbf 1^\top A_t
			=B-H_{T+1}\le B.
		\]
	\end{proof}
	
	\subsection{Direct-Dirichlet Nesting}
	\label{app:proof-dirichlet-nesting}
	
	\begin{proof}[Proof of Proposition~\ref{prop:dirichlet-nesting-kdd}]
		Condition on the fixed state \(S_t=s\) and suppress it from the notation.
		For \(m=0,\ldots,M\), let \(Y_m\) be independent unit-rate Gamma
		variables with shape \(\eta_{mt}\), and define
		\[
			Y_+=\sum_{m=0}^M Y_m,\qquad
			Y_\Sigma=\sum_{m=1}^M Y_m,\qquad
			\eta_{+t}=\sum_{m=1}^M\eta_{mt}.
		\]
		The standard Gamma representation of the joint Dirichlet actor in
		Section~\ref{sec:beta-dirichlet} is
		\(\widetilde P_{mt}=Y_m/Y_+\), \(m=0,\ldots,M\), where
		\(\widetilde P_{0t}\) is the reserved fraction.  Its total spending
		fraction is therefore
		\[
			G_t=\sum_{m=1}^M\widetilde P_{mt}
			=\frac{Y_\Sigma}{Y_\Sigma+Y_0}.
		\]
		Gamma aggregation gives
		\(Y_\Sigma\sim\operatorname{Gamma}(\eta_{+t},1)\), independently of
		\(Y_0\sim\operatorname{Gamma}(\eta_{0t},1)\).  Hence
		\[
			G_t\sim\operatorname{Beta}(\eta_{+t},\eta_{0t}).
		\]
		
		Conditional city shares are obtained by normalizing only the city
		components:
		\[
			P_{mt}
			=\frac{\widetilde P_{mt}}{G_t}
			=\frac{Y_m}{Y_\Sigma},
			\qquad m=1,\ldots,M.
		\]
		The Gamma normalization property gives
		\[
			P_t\sim
			\operatorname{Dirichlet}(\eta_{1t},\ldots,\eta_{Mt})
		\]
		and makes \(P_t\) independent of \(Y_\Sigma\).  Because \(Y_0\) is also
		independent of the city Gamma variables, \(P_t\) is independent of
		\(G_t\).  Thus
		\(G_t\perp P_t\mid S_t=s\), matching the conditional independence used by
		the actor in Section~\ref{sec:beta-dirichlet}.
		
		Moreover,
		\[
			H_t\widetilde P_{mt}
			=H_tG_tP_{mt},\qquad m=1,\ldots,M,
		\]
		so the direct actor induces exactly the Beta--Dirichlet action law with
		\[
			\kappa_{1t}=\eta_{+t},\qquad
			\kappa_{2t}=\eta_{0t},\qquad
			\mathvec{\eta}_t=(\eta_{1t},\ldots,\eta_{Mt}).
		\]
		Conversely, when a Beta--Dirichlet actor satisfies these equalities, the
		same independent Gamma construction recovers the corresponding joint
		Dirichlet law.  This proves inclusion.
		
		It remains to show that the inclusion is strict.  For \(H_t>0\) and an
		interior action, the factorization can be recovered from the executed
		action:
		\[
			G_t=\frac{\mathbf 1^\top A_t}{H_t},
			\qquad
			P_t=\frac{A_t}{\mathbf 1^\top A_t}.
		\]
		When \(M\ge2\), the Dirichlet city-share distribution is nondegenerate,
		and the Beta and Dirichlet parameter vectors are identifiable from their
		respective densities.  Therefore, a factorized actor with
		\(\kappa_{1t}\ne\sum_{m=1}^M\eta_{mt}\) cannot have the same action law as
		any joint \((M+1)\)-Dirichlet actor.  {These choices are available in the ideal family with unrestricted positive shapes, so the inclusion
		is strict.}
	\end{proof}
	
	\subsection{Boundary Mass under Gaussian Projection}
	\label{app:proof-projection-boundary}
	
	\begin{prop}[Projection boundary mass]
		\label{prop:projection-boundary-kdd}
		Fix a state with \(H_t>0\).  Let \(A_t^{\mathrm{prop}}\) have a nonsingular
		Gaussian distribution on \(\mathbb R^M\), and execute
		\(A_t=\Pi_{\mathcal A(S_t)}(A_t^{\mathrm{prop}})\).  Then
		\[
		\Pr\{A_t\in\partial\mathcal A(S_t)\}
		=\Pr\{A_t^{\mathrm{prop}}\notin\mathcal A(S_t)\}>0.
		\]
		Hence the executed-action distribution has a singular boundary component.
		The Gaussian density and its differential entropy describe the proposal
		before projection.
	\end{prop}
	
	\begin{proof}[Proof of Proposition~\ref{prop:projection-boundary-kdd}]
		Write \(\mathcal C=\mathcal A(S_t)\).  For \(H_t>0\), \(\mathcal C\) is a
		bounded, full-dimensional, closed convex polytope.  Its complement
		contains a nonempty open set.  A nonsingular Gaussian has a positive
		density everywhere on \(\mathbb R^M\), and therefore
		\[
			\Pr\{A_t^{\mathrm{prop}}\notin\mathcal C\}>0.
		\]
		
		Consider a proposal \(u\notin\mathcal C\) and its Euclidean projection
		\(a=\Pi_{\mathcal C}(u)\).  The point \(a\) cannot lie in the interior of
		\(\mathcal C\).  If it did, a small open ball around \(a\) would be
		contained in \(\mathcal C\).  Moving from \(a\) a sufficiently small
		distance toward \(u\) would then give another feasible point that is
		closer to \(u\), contradicting the definition of \(a\) as the nearest
		feasible point.  Hence every proposal outside \(\mathcal C\) is projected
		onto \(\partial\mathcal C\).
		
		If \(u\in\mathcal C\), projection leaves it unchanged:
		\(\Pi_{\mathcal C}(u)=u\).  The boundary of a full-dimensional polytope
		is a finite union of lower-dimensional faces and has zero
		\(M\)-dimensional Lebesgue measure.  Since a nonsingular Gaussian is
		absolutely continuous,
		\(\Pr\{A_t^{\mathrm{prop}}\in\partial\mathcal C\}=0\).  The executed
		action lies on the boundary exactly when the proposal is outside
		\(\mathcal C\), apart from this probability-zero event.  Therefore
		\[
			\Pr\{\Pi_{\mathcal C}(A_t^{\mathrm{prop}})
			\in\partial\mathcal C\}
			=\Pr\{A_t^{\mathrm{prop}}\notin\mathcal C\}>0.
		\]
		Thus the executed-action law assigns positive probability to the
		Lebesgue-null set \(\partial\mathcal C\). A density with respect to
		\(M\)-dimensional volume alone cannot describe the full law.
	\end{proof}

\subsection{Bounds on expected net reward for one remaining allocation}
\label{app:one-step}
Set $T=1$, fix $S_1=s$ and $H_1=B\ge0$, and write
$\mathcal A_B=\{a\ge0:\mathbf1^\top a\le B\}$. For each feasible
allocation $a$, define the expected net rewards in the target environment
and in the fitted simulator, respectively, as
$r(a)=\mathbb E[\mathbf1^\top Z_1\mid s,a]-\mathbf1^\top a$ and
$\widehat r_q(a)=\mathbb E_{\widehat{\mathcal M}_q}[\mathbf1^\top\widetilde Z_1
\mid s,a]-\mathbf1^\top a$. The second expectation averages over simulated
responses with the fitted model held fixed. Spending is known once $a$ is chosen.

\begin{asmp}[Uniform reward error]\label{as:uniform}
On $\mathcal A_B$, which is compact and nonempty, $r,\widehat r_q,b_q$
are finite and continuous and $b_q\ge0$. On an event $\mathcal E_q$,
$|\widehat r_q(a)-r(a)|\le b_q(a)$ holds for every $a\in\mathcal A_B$
simultaneously. The event may depend on the data and fitted model.
\end{asmp}
Write $L_q=\widehat r_q-b_q$ and $U_q=\widehat r_q+b_q$. Let $a^\star$
maximize $r$. Suppose $\widehat a_q$ is feasible and satisfies
$L_q(\widehat a_q)\ge\max_{a\in\mathcal A_B}L_q(a)-\varepsilon_q$,
where $\varepsilon_q=\varepsilon_{\mathrm{opt},q}\ge0$. Continuity and
compactness ensure the two maxima exist. The optimization tolerance
$\varepsilon_q$ measures how closely the candidate maximizes the lower
bound $L_q$.

\begin{prop}[One-step reward and suboptimality bounds]\label{prop:one-step-extended}
On $\mathcal E_q$, $r(\widehat a_q)\ge L_q(\widehat a_q)$. The gap to the
optimal expected net reward satisfies
\begin{equation}\label{eq:one-step-bound}
0\le r(a^\star)-r(\widehat a_q)\le 2b_q(a^\star)+\varepsilon_q .
\end{equation}
For any feasible reference $a_0$,
$r(\widehat a_q)-r(a_0)\ge L_q(\widehat a_q)-U_q(a_0)$.
\end{prop}
\begin{proof}
Uniform coverage gives $L_q(a)\le r(a)\le U_q(a)$ for every feasible
$a$, including the data-dependent $\widehat a_q$. In particular,
\[
\begin{aligned}
r(a^\star)&\le L_q(a^\star)+2b_q(a^\star)\\
&\le L_q(\widehat a_q)+\varepsilon_q+2b_q(a^\star)\\
&\le r(\widehat a_q)+\varepsilon_q+2b_q(a^\star).
\end{aligned}
\]
Maximality of $a^\star$ gives the lower bound on the loss. Subtracting the
upper bound at $a_0$ from the lower bound at $\widehat a_q$ gives the last claim.
\end{proof}

\begin{calibLemma}[Calibration at a fixed state]\label{lem:calib-extended}
	Fix the state and fitted model. Before observing calibration outcomes, choose
	\(J\ge1\) feasible actions \(a^{(j)}\) and sample sizes \(n_j\ge1\). Use target
	observations independent of model fitting. At each action, assume the \(n_j\)
	net rewards are independent, have mean \(r(a^{(j)})\), and lie in an interval of
	known width at most \(W\). Suppose \(r\) is \(L_r\)-Lipschitz in Euclidean norm
	for a known \(L_r\), and \(\widehat r_q\) is continuous. For \(0<\delta<1\), let
	\(\overline R_j\) be the sample mean and
	\(c_j=W\sqrt{\log(2J/\delta)/(2n_j)}\). Then
	\begin{equation}\label{eq:finite-calib}
		\begin{aligned}
			b_q^{\mathrm{cal}}(a)=\min_{1\le j\le J}\big\{
			&|\widehat r_q(a)-\overline R_j|+c_j\\[-2pt]
			&+L_r\|a-a^{(j)}\|_2\big\}
		\end{aligned}
	\end{equation}
	bounds \(|\widehat r_q(a)-r(a)|\) for every \(a\in\mathcal A_B\)
	simultaneously with conditional probability at least \(1-\delta\).
\end{calibLemma}
\begin{proof}
Hoeffding's inequality bounds the probability of
$|\overline R_j-r(a^{(j)})|>c_j$ by $\delta/J$. A union bound ensures that all
$J$ deviations are at most their radii on an event of probability at least
$1-\delta$. On this one event, for arbitrary $a$ and each $j$, the triangle
inequality bounds the prediction error by
\[
|\widehat r_q(a)-\overline R_j|+
|\overline R_j-r(a^{(j)})|+|r(a^{(j)})-r(a)|.
\]
The last two terms are bounded by $c_j$ and $L_r\|a-a^{(j)}\|_2$.
Taking the minimum over $j$ preserves this upper bound on the prediction
error for every $a$. The radii and distances are nonnegative, and a finite minimum of continuous functions is continuous. Thus the envelope is nonnegative and continuous.
\end{proof}

\begin{cor}[Convergence of the one-step expected reward]\label{cor:value-extended}
Hold the state and target reward fixed across rounds. On a common event on
which Assumption~\ref{as:uniform} and the optimization condition hold for all
$q$, suppose $\sup_{a\in\mathcal A_B}b_q(a)\to0$ and $\varepsilon_q\to0$.
Then $r(\widehat a_q)\to\max_{a\in\mathcal A_B}r(a)$.
\end{cor}
\begin{proof}
Bound the loss in Eq.~\eqref{eq:one-step-bound} by
$2\sup_a b_q(a)+\varepsilon_q$. This nonnegative upper bound tends to zero.
The argument permits several maximizing actions.
\end{proof}

\begin{cor}[Comparison with a reference allocation]\label{cor:improve-extended}
On $\mathcal E_q$, if $L_q(\widehat a_q)\ge U_q(a^{\mathrm{ref}})$ for a
feasible reference at the same state, then $r(\widehat a_q)\ge r(a^{\mathrm{ref}})$.
If $L_q(\widehat a_q)>U_q(a^{\mathrm{ref}})$, the candidate has strictly
higher expected net reward. This comparison uses only the simultaneous error bound.
\end{cor}
\begin{proof}
On $\mathcal E_q$ we have
$r(\widehat a_q)\ge L_q(\widehat a_q)\ge U_q(a^{\mathrm{ref}})\ge r(a^{\mathrm{ref}})$.
For a sequence of decisions in the same target problem, keep the reference
whenever the test fails and use the accepted decision as the next reference.
If, conditional on the past, each round's envelope failure probability is at
most $\delta_q$ and $\sum_q\delta_q\le\delta$, total probability and a union
bound give simultaneous coverage with probability at least $1-\delta$.
The displayed inequalities then apply at every accepted update.
\end{proof}

\paragraph{Interpretation for the training procedure.}
Lemma~\ref{lem:calib-extended} requires held-out outcomes at specified
actions, a known reward range and a known Lipschitz constant. The synthetic
model's unbounded noise violates the range assumption. The distance term \(L_r\|a-a^{(j)}\|_2\) can make the bound loose far from the calibration actions. For Proposition~\ref{prop:one-step-extended},
the penalty must bound reward error at every feasible action. Scaling the
bootstrap disagreement or adding the Grid support penalty does not establish
this bound.

The tolerance $\varepsilon_q$ must cover any gap to the maximum
of $L_q$ due to a different training objective, entropy regularization,
the actor class or incomplete optimization. The neural training runs do
not establish the convergence conditions of Corollary~\ref{cor:value-extended}.
Grid checkpoint selection uses simulated returns. Corollary~\ref{cor:improve-extended}
requires bounds on the expected net rewards in the target environment.
\par
	
\end{document}